\documentclass[11pt,letterpaper]{article}

\usepackage[margin=1in]{geometry}
\usepackage[T1]{fontenc}
\usepackage{lmodern}
\usepackage{amsmath,amssymb,amsthm}
\usepackage{booktabs}
\usepackage{array}
\usepackage{graphicx}
\usepackage{placeins}
\usepackage{xcolor}
\usepackage{tikz}
\usetikzlibrary{arrows.meta,calc}
\usepackage{algorithm}
\usepackage[round,authoryear]{natbib}
\usepackage[font=small,labelfont=bf]{caption}
\DeclareCaptionFont{qualcompact}{\fontsize{9.5}{12}\selectfont}
\usepackage{subcaption}
\usepackage{url}
\usepackage{hyperref}

\hypersetup{
  colorlinks=true,linkcolor=black,citecolor=black,urlcolor=blue,
  pdftitle={Temporally Rotated Contrast Guidance for Text-to-Video Diffusion Models},
  pdfauthor={Dongze Wu, Litong Liu, Hongyu Xue, Jing Qi, Xuanzhou Chen}
}

\newcommand{\R}{\mathbb{R}}
\newcommand{\E}{\mathbb{E}}
\newcommand{\Prob}{\mathbb{P}}
\newcommand{\Id}{\mathbf{I}}
\newcommand{\one}{\mathbf{1}}

\newcommand{\Hgroup}{\mathcal{H}}
\newcommand{\Mset}{\mathcal{M}}
\newcommand{\Lset}{\mathcal{L}}
\newcommand{\Vspace}{\mathcal{V}}

\newcommand{\dQ}{n_{Q}}
\newcommand{\dS}{n_{S}}

\newcommand{\vc}{v_{c}}
\newcommand{\vu}{v_{\varnothing}}
\newcommand{\vw}{v_{\mathrm{weak}}}
\newcommand{\vcfg}{v_{\mathrm{CFG}}}
\newcommand{\vcon}{v_{\mathrm{con}}}
\newcommand{\vtrcg}{v_{\mathrm{TRCG}}}

\newcommand{\ecfg}{e_{\mathrm{CFG}}}
\newcommand{\econ}{e_{\mathrm{con}}}
\newcommand{\etrcg}{e_{\mathrm{TRCG}}}

\newcommand{\Tipagop}{\Pi}

\newcommand{\qcfg}{q_{\mathrm{CFG}}}
\newcommand{\qcon}{q_{\mathrm{con}}}
\newcommand{\qtrcg}{q_{\mathrm{TRCG}}}
\newcommand{\qstar}{q_{\star}}
\newcommand{\rcfg}{r_{\mathrm{CFG}}}

\newcommand{\trcg}{\textnormal{\textsc{TRCG}}}

\newcommand{\cfg}{\textnormal{\textsc{CFG}}}

\newcommand{\mocg}{\textnormal{\textsc{MO-CG}}}
\newcommand{\iocg}{\textnormal{\textsc{IO-CG}}}

\newcommand{\norm}[1]{\left\lVert #1\right\rVert}
\newcommand{\inner}[2]{\left\langle #1,#2\right\rangle}
\newcommand{\abs}[1]{\left\lvert #1\right\rvert}

\newcommand{\range}{\operatorname{range}}

\newcommand{\argmin}{\operatorname*{arg\,min}}

\newcommand{\atantwo}{\operatorname{atan2}}
\newcommand{\angg}{\sphericalangle}

\newcommand{\NumPrompts}{326}

\newcommand{\ManifestHash}{\texttt{658dea95\ldots 392836691}}
\newcommand{\TcfgScale}{5.0}
\newcommand{\PagScale}{2.8}
\newcommand{\PagWindow}{$(0.01,0.20)$}
\newcommand{\StabilityEpsVal}{10^{-6}}

\newcommand{\DevPrompts}{20}
\newcommand{\DevSeeds}{57721, 65537, 74653}
\newcommand{\HoldoutSeeds}{104729, 130363, 1000033}

\newcommand{\BackboneA}{Wan 2.1 T2V-1.3B}
\newcommand{\BackboneB}{HunyuanVideo 1.5}
\newcommand{\BackboneC}{CogVideoX1.5-5B}
\newcommand{\ParamsA}{1.3B}
\newcommand{\ParamsB}{8.3B}
\newcommand{\ParamsC}{5B}

\newcommand{\ResA}{$832\times480$}
\newcommand{\ResB}{$848\times480$}
\newcommand{\ResC}{$1360\times768$}
\newcommand{\FramesA}{33}
\newcommand{\FramesB}{121}
\newcommand{\FramesC}{81}
\newcommand{\FpsA}{16}
\newcommand{\FpsB}{24}
\newcommand{\FpsC}{16}
\newcommand{\StepsA}{30}
\newcommand{\StepsB}{50}
\newcommand{\StepsC}{50}
\newcommand{\CfgScaleA}{3.0}
\newcommand{\CfgScaleB}{6.0}
\newcommand{\CfgScaleC}{6.0}
\newcommand{\LayersA}{$[7,8,9]$ of 30}
\newcommand{\LayersB}{$[14,15,16]$ of 54}
\newcommand{\LayersC}{$[10,11,12]$ of 42}
\newcommand{\BranchA}{60}
\newcommand{\BranchB}{100}
\newcommand{\BranchC}{100}
\newcommand{\BranchMaxA}{66}
\newcommand{\BranchMaxB}{109}
\newcommand{\BranchMaxC}{109}

\newcommand{\LatentChannels}{16}
\newcommand{\LatentFrames}{9}
\newcommand{\LatentHeight}{60}
\newcommand{\LatentWidth}{104}

\newcommand{\InnovationDim}{798{,}720}
\newcommand{\RandomCosScaleVal}{1.1\times10^{-3}}

\newcommand{\FRcfgA}{3.74}
\newcommand{\FRpagA}{4.19}
\newcommand{\FRtcfgA}{2.90}
\newcommand{\FRczA}{3.54}
\newcommand{\FRstgA}{5.38}
\newcommand{\FRtipagA}{1.24}
\newcommand{\FRcfgB}{5.08}
\newcommand{\FRpagB}{4.64}
\newcommand{\FRtcfgB}{3.53}
\newcommand{\FRczB}{2.49}
\newcommand{\FRstgB}{3.74}
\newcommand{\FRtipagB}{1.52}
\newcommand{\FRcfgC}{3.83}
\newcommand{\FRpagC}{5.91}
\newcommand{\FRtcfgC}{3.37}
\newcommand{\FRczC}{4.25}
\newcommand{\FRstgC}{1.76}
\newcommand{\FRtipagC}{1.88}

\newcommand{\AuditClips}{120}

\newcommand{\VSVarExplained}{90.8}

\newcommand{\cmark}{\ensuremath{\checkmark}}
\newcommand{\xmark}{\ensuremath{\times}}

\newcommand{\trcgname}{\textbf{TRCG}}
\newcommand{\trcgtable}{\trcgname{}~\textnormal{(ours)}}

\newcommand{\fiverulelabels}{%
  \foreach \lab/\y in {CFG/0.903, PAG/0.704, TCFG/0.504,
      {CFG-Zero$^\star$}/0.305, {\textbf{TRCG}}/0.097}
    {\node[anchor=east] at (0,\y) {\lab};}}

\newcommand{\fourframeheaders}{%
  \foreach \f/\x in {0/0.124, 10/0.375, 21/0.625, 32/0.876}
    {\node[anchor=south] at (\x,1) {frame \f};}}
\newcommand{\sixframeheaders}{%
  \foreach \f/\x in {0/0.082, 6/0.249, 13/0.417, 19/0.584, 26/0.751, 32/0.918}
    {\node[anchor=south] at (\x,1) {frame \f};}}

\tikzset{
  hlgood/.style={draw=green!60!black, line width=1.2pt, rounded corners=1.5pt},
  hlbad/.style={draw=red!80!black, line width=1pt,
    dash pattern=on 2.5pt off 1.5pt, rounded corners=1.5pt},
  hlhalo/.style={draw=white, line width=2.2pt, rounded corners=1.5pt}}
\newcommand{\setgrid}[4]{%
  \def\gridnc{#1}\def\gridnr{#2}\def\gridcw{#3}\def\gridch{#4}%
  \def\gridgap{6}\def\gridlastgap{16}}
\newcommand{\gbox}[7][hlgood]{%
  \pgfmathsetmacro{\gW}{\gridnc*\gridcw+(\gridnc-1)*\gridgap}%
  \pgfmathsetmacro{\gH}{\gridnr*\gridch+(\gridnr-2)*\gridgap+\gridlastgap}%
  \pgfmathsetmacro{\gX}{#3*(\gridcw+\gridgap)}%
  \pgfmathsetmacro{\gY}{#2*(\gridch+\gridgap)+(#2==\gridnr-1)*(\gridlastgap-\gridgap)}%
  \foreach \gstyle in {hlhalo,#1}
    \draw[\gstyle] ({(\gX+#4*\gridcw)/\gW},{1-(\gY+#5*\gridch)/\gH}) rectangle
      ({(\gX+#6*\gridcw)/\gW},{1-(\gY+#7*\gridch)/\gH});}

\newcommand{\sixrulepair}[6]{%
  \resizebox{\textwidth}{!}{%
  \begin{tikzpicture}[font=\footnotesize]
    \node[anchor=south west, inner sep=0] (a) at (0,0)
      {#1};
    \node[anchor=south west, inner sep=0] (b) at ([xshift=3pt]a.south east)
      {#2};
    \node[anchor=south] at ([yshift=12pt]a.north) {#3};
    \node[anchor=south] at ([yshift=12pt]b.north) {#4};
    \setgrid{4}{6}{400}{230}
    \def\gridgap{2}\def\gridlastgap{6}
    \begin{scope}[x={(a.south east)}, y={(a.north west)}]
      \foreach \lab/\rowindex in {CFG/0,PAG/1,TCFG/2,
          {CFG-Zero$^\star$}/3,STG/4,{\textbf{TRCG}}/5} {
        \pgfmathsetmacro{\compacty}{1-(\rowindex*232+(\rowindex==5)*4+115)/1394}
        \node[anchor=east,inner xsep=1pt] at (0,\compacty)
          {\scalebox{0.92}{\lab}};
      }
      \fourframeheaders
      #5
    \end{scope}
    \begin{scope}[shift={(b.south west)}, x={($(b.south east)-(b.south west)$)},
        y={($(b.north west)-(b.south west)$)}]
      \fourframeheaders
      #6
    \end{scope}
  \end{tikzpicture}}}

\newcommand{\appexample}[5]{%
  \resizebox{\textwidth}{!}{%
  \begin{tikzpicture}[font=\footnotesize]
    \node[anchor=south west, inner sep=0] (a) at (0,0)
      {#1};
    \node[anchor=south] at ([yshift=12pt]a.north) {#2};
    \setgrid{6}{#4}{400}{230}
    \begin{scope}[x={(a.south east)}, y={(a.north west)}]
      #3
      \sixframeheaders
      #5
    \end{scope}
  \end{tikzpicture}}}

\DeclareCaptionLabelFormat{openingpanel}{Figure~\thefigure(#2)}
\newcommand{\teasergrid}[7]{%
  \resizebox{\linewidth}{!}{%
  \begin{tikzpicture}[font=\footnotesize]
    \node[anchor=south west,inner sep=0] (g) at (0,0)
      {#1};
    \setgrid{6}{3}{#2}{#3}
    \begin{scope}[x={(g.south east)},y={(g.north west)}]
      \foreach \lab/\rowindex/\teasernote/\teasernotecolor in
        {CFG/0/{#5}/black!60,PAG/1/{#6}/black!60,{\textbf{TRCG}}/2/{#7}/green!45!black} {
        \pgfmathsetmacro{\teasery}{1-(\rowindex*(#3+6)+(\rowindex==2)*10+#3/2)/(3*#3+22)}
        \node[anchor=east,align=center,text width=0.13\linewidth] at (0,\teasery)
          {{\small\lab}\\{\footnotesize\color{\teasernotecolor}\teasernote}};
      }
      \foreach \f/\x in {0/0.082,6/0.249,13/0.416,19/0.584,26/0.751,32/0.918}
        {\node[anchor=south] at (\x,1) {frame \f};}
      #4
    \end{scope}
  \end{tikzpicture}}}

\newtheorem{theorem}{Theorem}
\newtheorem{proposition}[theorem]{Proposition}
\newtheorem{corollary}[theorem]{Corollary}
\newtheorem{lemma}[theorem]{Lemma}
\theoremstyle{definition}

\title{\bfseries Temporally Rotated Contrast Guidance\\
for Text-to-Video Diffusion Models}

\author{%
  \normalsize\textbf{Dongze Wu\thanks{Corresponding author. Email: \texttt{dwu381@gatech.edu}.} \quad Litong Liu \quad Hongyu Xue \quad Jing Qi \quad Xuanzhou Chen}\\[0.4em]
  \small Georgia Institute of Technology
}
\date{}

\begin{document}

\setcounter{footnote}{1}
\maketitle

\begin{abstract}
Text-to-video models can generate high-quality individual frames, yet the
resulting videos can exhibit temporal inconsistencies or limited motion. Training-free contrast guidance compares the model's prediction with that of a weakened copy of the model and adds the difference on top of classifier-free guidance (CFG). However, the contrast term alters both the direction and the magnitude of the guidance across frames. The direction change carries useful temporal information, but the magnitude change moves the guidance away from the tuned CFG strength, which may cause flicker or near-static videos. Lowering the contrast weight does not solve this, since it weakens both changes together. We propose Temporally Rotated Contrast Guidance (\trcg), which keeps the direction change and removes the undesired magnitude change. At each denoising step, \trcg{} takes the direction of the guidance across frames from contrast guidance, rescales it to the magnitude of CFG, and keeps CFG's component shared by all frames. \trcg{} has a closed form and adds no new hyperparameters. On three text-to-video models (Wan~2.1, HunyuanVideo~1.5 and CogVideoX1.5), \trcg{} improves both temporal consistency and motion over CFG, and scores higher than additive contrast guidance on most metrics. These gains require only 7--9\% extra generation time.
\end{abstract}


\section{Introduction}
\label{sec:introduction}

Text-to-video diffusion and flow-matching models generate high-quality individual frames~\citep{wan2025,hunyuan2025hv15,yang2025cogvideox}, but generating temporally coherent videos with natural motion remains difficult: subjects change appearance, backgrounds drift, and motion is often limited. For a pretrained model, inference-time guidance can improve generation without retraining. Classifier-free guidance (CFG)~\citep{ho2022classifierfree} extrapolates from the prediction without the prompt toward the prediction with the prompt, which strengthens prompt adherence. The strength of CFG is set by a guidance scale, which is usually tuned for each model to balance prompt adherence and visual quality.

Contrast guidance is a training-free way to add a second guidance signal. It weakens the model, for example by perturbing its attention or skipping layers, and takes the difference between the full and the weakened predictions. This difference points toward the structure that the full model captures but the weakened model loses, such as the relations between frames, so adding it strengthens this structure. Methods such as Perturbed-Attention Guidance (PAG)~\citep{ahn2024pag} and Spatiotemporal Skip Guidance (STG)~\citep{hyung2025stg} scale this difference by a contrast weight and add it to the CFG prediction. However, on video, adding it directly changes not only the direction of the guidance across frames but also its magnitude, moving the guidance away from the tuned CFG strength, which may cause flicker or near-static videos.

\begin{figure}[t]
  \centering
  \captionsetup[subfigure]{labelformat=openingpanel,labelsep=colon}
  \phantomcaption
  \label{fig:teaser}
  \begin{subfigure}{\linewidth}
    \centering
    \teasergrid{\includegraphics[width=0.86\linewidth]{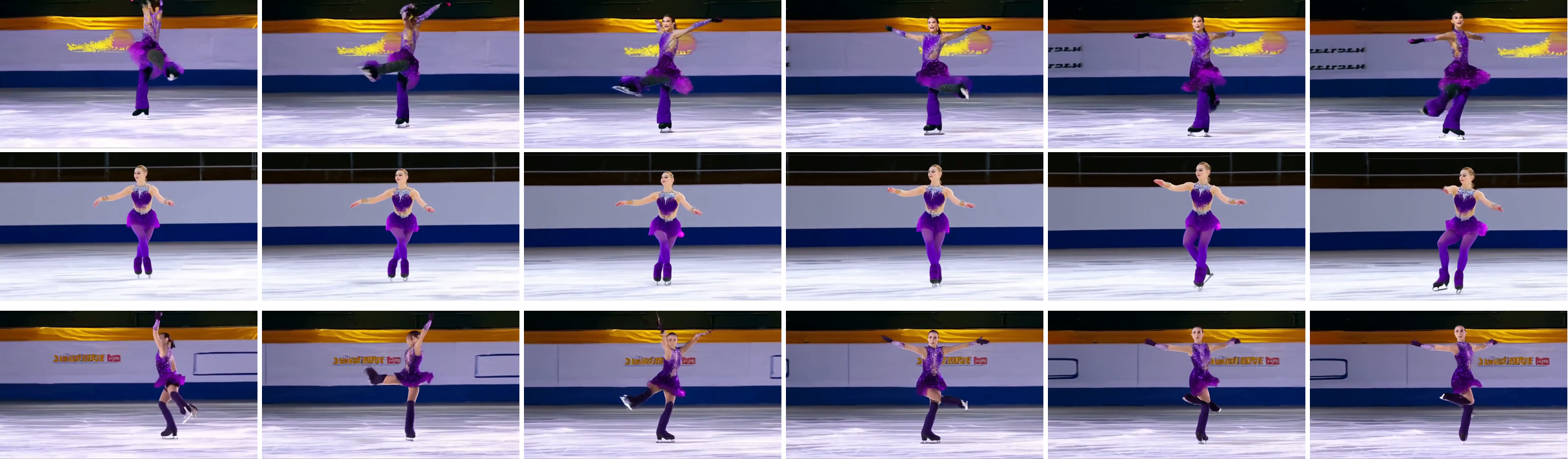}}{400}{230}{%
      \gbox[hlbad]{0}{3}{0.554808}{0.50}{0.734038}{0.72}
      \gbox[hlbad]{0}{4}{0.510000}{0.54}{0.700433}{0.94}
      \gbox{2}{3}{0.554808}{0.50}{0.734038}{0.72}
      \gbox{2}{4}{0.510000}{0.54}{0.700433}{0.94}}
      {missing and\\merged legs}{frozen on\\two feet}{clean\\one-leg spin}
    \caption{Prompt: \emph{``A figure skater in a sparkling purple costume \textbf{spins on one leg} on an ice rink''}. \BackboneA{}, with matched initial noise (seed 161803).}
    \label{fig:teaser-skater}
  \end{subfigure}
  \par\medskip
  \begin{subfigure}{\linewidth}
    \centering
    \teasergrid{\includegraphics[width=0.86\linewidth]{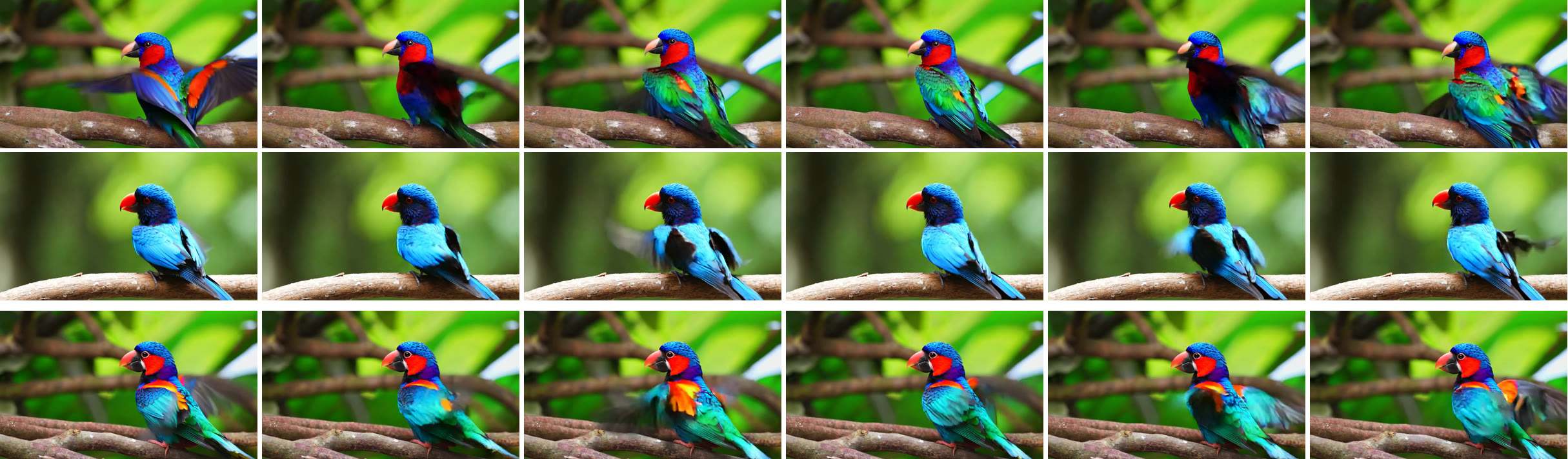}}{400}{230}{%
      \gbox[hlbad]{0}{1}{0.435}{0.170}{0.945}{0.995}
      \gbox[hlbad]{0}{4}{0.470}{0.170}{0.995}{0.995}
      \gbox[hlbad]{1}{1}{0.440}{0.180}{0.965}{0.995}
      \gbox{2}{1}{0.435}{0.160}{0.965}{0.995}
      \gbox{2}{4}{0.455}{0.160}{0.995}{0.995}}
      {dark body}{blue plumage}{orange chest\\green wings}
    \caption{Prompt: \emph{``A blue-headed rainbow lorikeet with an orange-red beak
    flutters its \textbf{green wings} on a branch, flashing \textbf{bright orange feathers}''}.
    Same model and seed as (a). Boxes mark errors (red) and preserved details
    (green); Figure~\ref{fig:app-skater} compares additional methods.}
    \label{fig:teaser-lorikeet}
  \end{subfigure}
\end{figure}

On video, the guidance does not update every frame in the same way: its \emph{direction} describes how the updates differ between frames, and its \emph{magnitude} how much. With CFG alone, the magnitude is set by the guidance scale, tuned for each model. Adding contrast guidance changes both. The direction change is the useful part, carrying the contrast's temporal information. The magnitude change might be harmful: a larger one updates the frames too differently and can cause flicker, a smaller one too uniformly, making the video nearly static. Figure~\ref{fig:teaser} shows such failures with PAG, which adds the contrast directly to CFG: the skater barely moves, and the lorikeet has the wrong plumage colours. Lowering the contrast weight does not help, as it weakens both changes.

To keep the direction change but not the magnitude change, we need to measure the two separately. We look at the \emph{guidance increment}, the change that guidance makes to the model's prediction with the prompt, and split it into two parts. The \emph{frame-shared component} is its average over frames, which changes every frame in the same way. The \emph{frame-varying component} is the rest, which holds the differences between frames. In these terms, the magnitude is the size of the frame-varying component, and the direction is the pattern it describes, that is, which regions change from frame to frame and how.

We propose \textbf{Temporally Rotated Contrast Guidance (\trcg)}, which keeps the direction change and removes the undesired magnitude change. At each denoising step, \trcg{} takes the frame-varying component from additive contrast guidance, rescales it to the magnitude of CFG's frame-varying component, and adds CFG's frame-shared component. In this way, the contrast can rotate the guidance across frames but cannot amplify it. \trcg{} has a closed form and adds no hyperparameters.

We support our method both theoretically and experimentally. Theoretically, we prove that it (i)~is the closest update to additive contrast guidance among all updates that keep CFG's frame-shared component and frame-varying magnitude, (ii)~never moves far from CFG, however large the contrast weight, and (iii)~is closer to the ideal frame-varying update than CFG when the contrast gives a better direction, and than additive contrast guidance when CFG gives a better magnitude. Experimentally, on three text-to-video models (Wan~2.1, HunyuanVideo~1.5 and CogVideoX1.5), it improves both temporal consistency and motion over CFG and outperforms additive contrast guidance on most metrics, at only 7--9\% extra generation time.

Our contributions are:
\begin{itemize}
  \item We show that, on video, additive contrast guidance changes both the direction and the magnitude of the guidance across frames, and that a single contrast weight cannot control the two separately.
\item We propose \trcg{}, a training-free method that takes only the direction of the guidance across frames from contrast guidance and keeps everything else from CFG. It has a closed form and adds no hyperparameters.
\item On three text-to-video models, \trcg{} improves both temporal consistency and motion over CFG and outperforms additive contrast guidance on most metrics.
\end{itemize}


\section{Related Work}
\label{sec:related}

\paragraph{Refining classifier-free guidance.}
CFG extrapolates from the unconditional toward the conditional
prediction~\citep{ho2022classifierfree}, and its effects on quality and
alignment have motivated many refinements. APG down-weights the
update component parallel to the conditional prediction and adds norm
control and momentum~\citep{sadat2025apg}. CFG++ reformulates guidance as
manifold-constrained sampling~\citep{chung2024cfgpp}. CFG-Zero$^\star$
rescales the unconditional velocity and zeros out the earliest flow-matching
steps~\citep{fan2025cfgzero}, and TCFG filters the unconditional prediction
using the geometry of the conditional and unconditional
scores~\citep{kwon2025tcfg}. Other methods restrict guidance to an interval
of noise levels~\citep{kynkaanniemi2024interval} or anneal the
conditioning~\citep{sadat2024cads}. These methods modify CFG itself, whereas \trcg{} keeps CFG and
changes how the difference from a weakened model is added to it.

\paragraph{Guidance from weakened models.}
A weakened or perturbed model loses structure the full model
captures, so their difference gives a second guidance signal that strengthens it. SAG blurs attended
regions~\citep{hong2023sag}, PAG sets self-attention maps to the
identity~\citep{ahn2024pag}, and SEG smooths attention~\citep{hong2024seg}. Autoguidance uses a
smaller, less-trained model~\citep{karras2024autoguidance}. For video, STG skips
spatiotemporal layers~\citep{hyung2025stg}. These methods differ mainly in
how the weakened model is built; PAG and STG then add the contrast to
CFG with a scalar weight. \trcg{} keeps the weakened model but uses the contrast only to reshape how CFG's update varies from frame to frame, keeping the size of this variation to avoid flicker or near-static videos.

\paragraph{Magnitude and direction in guidance.} Strong guidance can oversaturate samples, so several methods control its
magnitude or direction. CFG rescaling
and STG's rescaling step control the standard deviation of the guided
prediction~\citep{lin2024rescale,hyung2025stg}. ADG limits magnitude changes
while optimizing the guidance angle~\citep{jin2025adg}, and NAG normalizes
extrapolated attention features to stabilize negative
guidance~\citep{chen2025nag}. MDD combines a lightweight model's magnitudes
with cached large-model directions for speed~\citep{xu2026mdd}. These methods rescale a whole prediction, an
attention feature or a global update. \trcg{} instead constrains the guidance
increment along the frame axis, fixing its frame-shared component and
frame-varying magnitude to CFG's and letting the contrast change only the
frame-varying direction.

\paragraph{Inference-time video enhancement.}
Other training-free methods improve temporal structure by changing the
initial noise, attention or predicted latents. FreeInit refines the
low-frequency components of the initial noise~\citep{wu2024freeinit}, and
FreeNoise reschedules noise for longer videos~\citep{qiu2024freenoise}.
FreeLong blends frequency components in temporal
attention~\citep{lu2024freelong}, and ByTheWay aligns temporal attention
across blocks and amplifies its high-frequency
components~\citep{bu2025bytheway}. FlowMo optimizes predicted latents to
reduce patch-wise temporal variance~\citep{shaulov2025flowmo}, and VideoGuide
uses a second video model as a teacher~\citep{lee2025videoguide}. \trcg{}
instead only changes how existing network predictions are combined at each
step, through a closed-form rule.


\section{Guidance in Temporal Coordinates}
\label{sec:background}

\subsection{Setup}

\begin{figure}[t]
  \centering
  \includegraphics[width=\textwidth]{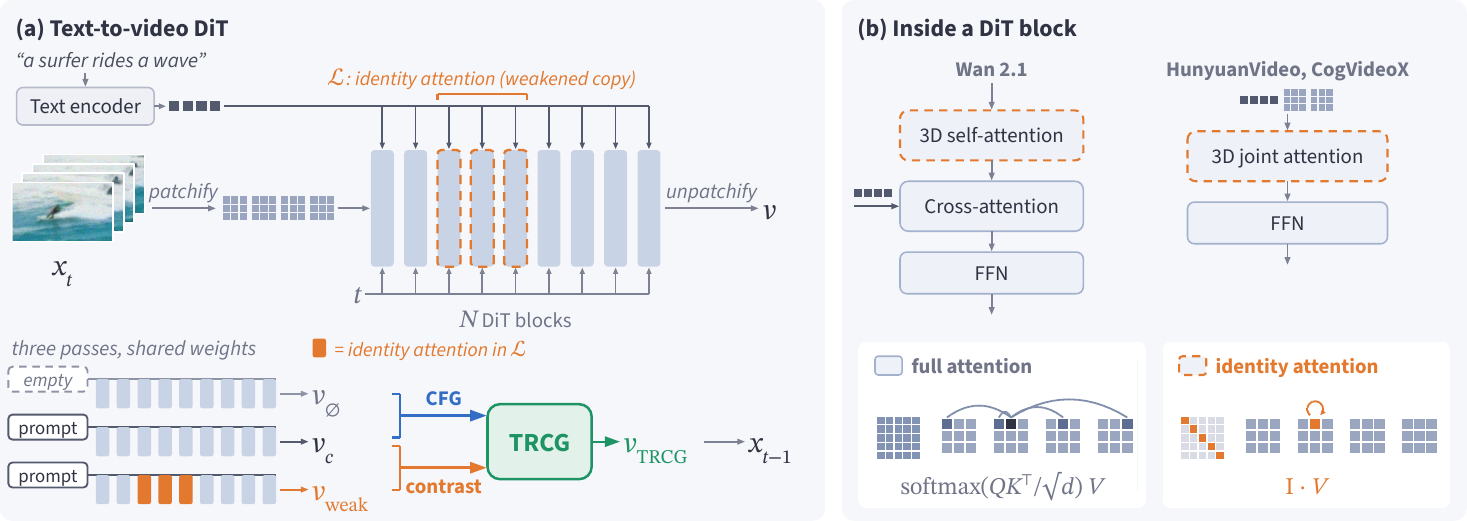}
  \caption{The three evaluations of contrast guidance. \textbf{(a)}~At each denoising step, one frozen DiT runs without the prompt ($\vu$), with the prompt ($\vc$), and with identity attention in blocks $\ell\in\Lset$ ($\vw$). \textbf{(b)}~Identity attention lets each token attend only to itself; text enters via cross-attention (Wan~2.1) or joint attention (HunyuanVideo~1.5, CogVideoX1.5). As these blocks pass no information between frames, $\vc-\vw$ points toward the frame relations that $\vw$ misses, and \trcg{} uses it to redirect the guidance (Figure~\ref{fig:geometry}).}
  \label{fig:architecture}
\end{figure}

We represent a latent video as a tensor $x \in \Vspace = \R^{C\times T\times H\times W}$, where $C$ is the number of channels, $T$ the number of latent frames, and $H\times W$ the spatial resolution. At every denoising step, the frozen network is evaluated twice on the current noisy latent $x_t$: once with the text prompt, which yields the conditional prediction $\vc$, and once without it, which yields the unconditional prediction $\vu$. Depending on the model, the network predicts the noise, the clean latent, or a velocity, and a diffusion or flow-matching sampler maps these predictions to the next latent~\citep{ho2020ddpm,song2021ddim,song2021sde,karras2022edm,lu2022dpmsolver,zhao2023unipc,lipman2023flow,liu2023rectified,albergo2023interpolants}. Classifier-free guidance~\citep[CFG;][]{ho2022classifierfree} combines the two predictions through a guidance scale $w\geq1$: \begin{equation} \vcfg=\vu+w(\vc-\vu). \label{eq:cfg} \end{equation}

CFG can be complemented by a second guidance signal. Contrast guidance builds this signal differently: rather than removing the prompt, it degrades the network itself. We write $\vw$ for the conditional prediction of that weakened copy. Members of the contrast-guidance family differ in how the network is weakened, whether by degrading its attention \citep{hong2023sag,ahn2024pag,hong2024seg,kim2026asag}, skipping or dropping blocks \citep{hyung2025stg,chen2026stochastic}, or shuffling intermediate tokens \citep{rajabi2025tpg}. Because we focus on the relation between frames, we adopt the identity-attention weakening of~\citet{ahn2024pag}: we replace the self-attention maps in a chosen set of layers $\Lset$ by the identity, so that each token attends only to itself and no information passes between tokens, within a frame or across frames. Figure~\ref{fig:architecture} shows the three network evaluations and where the identity attention acts inside the DiT. Most members of the family then add the contrast to CFG with a contrast weight $\lambda\geq0$, giving additive contrast guidance
\begin{equation} \vcon=\vcfg+\lambda(\vc-\vw). \label{eq:pag} \end{equation}
Table~\ref{tab:notation} summarizes the notation.

\begin{table}[t]
  \centering
  \caption{Notation. All quantities are evaluated at one fixed denoising step.}
  \label{tab:notation}
  \small
  \begin{tabular}{ll}
    \toprule
    Symbol & Meaning \\
    \midrule
    $\vc,\ \vu,\ \vw$ & conditional, unconditional and weakened conditional predictions \\
    $w,\ \lambda$ & CFG scale and contrast weight \\
    $e=v-\vc$ & guidance increment of a guided prediction $v$; $\ecfg$, $\econ$, $\etrcg$ \\
    $S,\ Q=\Id-S$ & frame-mean projector and its complement \\
    $s=S(\vc-\vw),\ g=Q(\vc-\vw)$ & frame-shared and frame-varying components of the raw contrast \\
    $\qcfg=Q\ecfg,\ \rcfg=\norm{\qcfg}$ & CFG's frame-varying component and its magnitude \\
    $\qcon=Q\econ=\qcfg+\lambda g$ & frame-varying component of additive contrast guidance \\
    $g=c_\parallel \qcfg+g_\perp$ & split of $g$ along and orthogonal to $\qcfg$ \\
    $\theta=\angg(\qcfg,\qcon)$ & angle between the frame-varying directions of $\qcfg$ and $\qcon$ \\
    \bottomrule
  \end{tabular}
\end{table}

\subsection{Frame-shared and frame-varying components}

To study how guidance changes the relation between frames, we first separate
what guidance adds from what the model already predicts for the prompt.
Equation~\eqref{eq:cfg} can be rewritten as $\vcfg=\vc+(w-1)(\vc-\vu)$:
CFG adds $(w-1)(\vc-\vu)$ to the conditional prediction, and nothing when
$w=1$. In general, the \emph{guidance increment} of a rule that returns a
prediction $v$ is $e=v-\vc$, so $e=0$ means no guidance. For CFG and for
additive contrast guidance, the increments are
\begin{equation}
  \ecfg=\vcfg-\vc=(w-1)(\vc-\vu),
  \qquad
  \econ=\vcon-\vc=\ecfg+\lambda(\vc-\vw).
  \label{eq:increments}
\end{equation}

A guidance increment has the same shape $e \in \R^{C\times T\times H\times W}$ as the latent, so we can ask how it changes from frame
to frame. For a general tensor $z\in\Vspace$, let $z_i$
denote frame $i$ of $z$, i.e., the slice $z_{:,i,:,:}$. The \emph{frame mean}
of $z$ is the average of its $T$ frames, taken separately at every channel and
pixel. We write $Sz\in\Vspace$ for the tensor with the same shape as $z$ in which
every one of the $T$ frames is replaced by the frame mean:
\begin{equation}
  (Sz)_i=\frac{1}{T}\sum_{j=1}^{T}z_j
  \qquad\text{for every frame } i=1,\ldots,T.
  \label{eq:S}
\end{equation}
Also, we define $Qz=z-Sz$ for what is left after subtracting the mean from every frame. Therefore, $Q=\Id-S$ and every tensor splits as $z=Sz+Qz$. We call $Sz$ the
\emph{frame-shared component} of $z$, since it is identical in all frames, and
$Qz$ its \emph{frame-varying component}. The two components are orthogonal
under the Euclidean inner product, so $\norm{z}^{2}=\norm{Sz}^{2}+\norm{Qz}^{2}$.

\begin{lemma}[The frame-varying norm measures frame disagreement]
\label{lem:dispersion}
For every $z\in\Vspace$,
\begin{equation}
  \norm{Qz}^{2}
  =\frac{1}{2T}\sum_{i=1}^{T}\sum_{j=1}^{T}\norm{z_i-z_j}^{2}.
  \label{eq:dispersion}
\end{equation}
\end{lemma}

Therefore, for a guidance increment $e$, $\norm{Qe}$
measures how differently guidance changes each frame: if $Qe=0$, every
frame receives the same change, and the larger $\norm{Qe}$, the more the
changes differ between frames. We call $\norm{Qe}$ the \emph{frame-varying
magnitude} of a guidance rule and $Qe/\norm{Qe}$ its \emph{frame-varying
direction}.

\subsection{Temporal Effects of Additive Contrast Guidance}
\label{sec:diagnosis}

Additive contrast changes CFG's frame-shared correction and frame-varying
magnitude. To separate these effects from its directional contribution,
we decompose the contrast relative to $Q\ecfg$.

Let $\qcfg=Q\ecfg$ be CFG's frame-varying component and $\rcfg=\norm{\qcfg}>0$ its frame-varying
magnitude. Like any tensor, the contrast has a frame-shared component $s=S(\vc-\vw)$
and a frame-varying component $g=Q(\vc-\vw)$. We split $g$ once more by comparing it
with $\qcfg$: the piece $c_\parallel \qcfg$, with $c_\parallel=\inner{\qcfg}{g}/\rcfg^{2}$,
points in the same direction as $\qcfg$, and the rest, $g_\perp=g-c_\parallel \qcfg$,
is perpendicular to it. Therefore, the added term is
\begin{equation}
  \vcon-\vcfg
  \;=\;\underbrace{\lambda s}_{\text{same in every frame}}
  \;+\;\underbrace{\lambda c_\parallel \qcfg}_{\text{rescales $\qcfg$}}
  \;+\;\underbrace{\lambda g_\perp}_{\text{new direction}} .
  \label{eq:pag-split}
\end{equation}
The first term, $\lambda s$, is the same in every frame, so it shifts the
change that CFG applies to the whole video. The second, $\lambda
c_\parallel\qcfg$, points along $\qcfg$, so it rescales CFG's frame-varying
component by $1+\lambda c_\parallel$, which can be larger or smaller than one.
Only the third term, $\lambda g_\perp$, is perpendicular to $\qcfg$: it is the
only term that changes CFG's frame-varying direction, and it carries the new
information from the weakened copy. The first two terms move CFG away from its
tuned setting by an amount set by $\lambda$, which may degrade motion or appearance consistency
(Figure~\ref{fig:teaser}). Our method therefore keeps CFG's
frame-shared component and frame-varying magnitude, and uses the contrast only
to choose the frame-varying direction.

\begin{figure}[!t]
  \centering
\definecolor{cfgc}{RGB}{52,110,196}
\definecolor{conc}{RGB}{226,121,46}
\definecolor{trcgc}{RGB}{30,148,100}
\definecolor{sharedc}{RGB}{120,122,142}
\definecolor{ditfill}{RGB}{234,241,251}
\definecolor{ditline}{RGB}{146,172,214}
\definecolor{panelc}{RGB}{246,247,251}
\tikzset{
  tile/.style={draw=black!25,line width=0.4pt,rounded corners=0.8pt},
  flow/.style={-{Stealth[length=4.8pt,width=4.1pt]},line width=0.95pt,black!55},
  vec/.style={line width=1.35pt,-{Stealth[length=5.6pt,width=4.8pt]}},
  ptitle/.style={font=\small\bfseries,text=black!90,anchor=west},
  lab/.style={font=\small,text=black!78},
  note/.style={font=\footnotesize,text=black!65},
}
\newcommand{\tsz}{0.52}
\newcommand{\blobtile}[6]{%
  \begin{scope}[shift={(#1,#2)}]
    \begin{scope}
      \clip[rounded corners=0.8pt] (0,0) rectangle (\tsz,\tsz);
      \fill[white] (0,0) rectangle (\tsz,\tsz);
      \shade[inner color=#3,outer color=white] (#4*\tsz,#5*\tsz) circle (#6*\tsz);
    \end{scope}
    \draw[tile] (0,0) rectangle (\tsz,\tsz);
  \end{scope}}
\newcommand{\sharedtile}[6]{\blobtile{#1}{#2}{#3}{#4}{#5}{#6}}
\makebox[\textwidth][c]{\resizebox{1.04\textwidth}{!}{%
\begin{tikzpicture}[x=1cm,y=1cm]
  \fill[panelc,rounded corners=5pt] (0,0) rectangle (4.60,4.55);
  \fill[panelc,rounded corners=5pt] (5.00,0) rectangle (12.80,4.55);
  \fill[panelc,rounded corners=5pt] (13.20,0) rectangle (19.00,4.55);
  \node[ptitle] at (0.18,4.30) {(a) Three predictions};
  \node[ptitle] at (5.18,4.30) {(b) Split along the frame axis};
  \node[ptitle] at (13.38,4.30) {(c) Norm-preserving rotation};
  \fill[black!35] (4.72,2.58) -- (4.92,2.70) -- (4.72,2.82) -- cycle;
  \fill[black!35] (12.92,2.58) -- (13.12,2.70) -- (12.92,2.82) -- cycle;

  \node[inner sep=0pt,draw=white,line width=0.6pt] at (0.72+3*0.10,2.40+3*0.12)
    {\includegraphics[width=1.20cm]{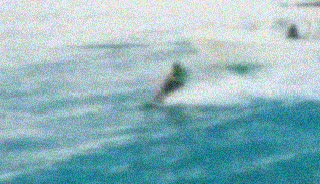}};
  \node[inner sep=0pt,draw=white,line width=0.6pt] at (0.72+2*0.10,2.40+2*0.12)
    {\includegraphics[width=1.20cm]{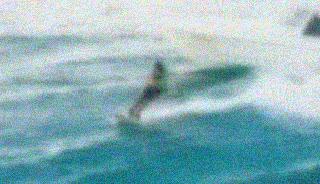}};
  \node[inner sep=0pt,draw=white,line width=0.6pt] at (0.72+1*0.10,2.40+1*0.12)
    {\includegraphics[width=1.20cm]{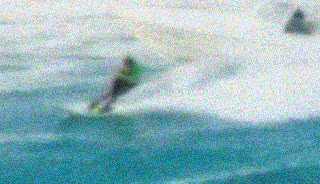}};
  \node[inner sep=0pt,draw=white,line width=0.6pt] at (0.72+0*0.10,2.40+0*0.12)
    {\includegraphics[width=1.20cm]{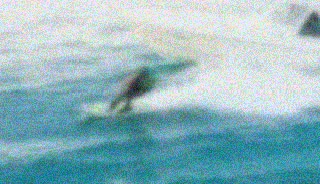}};
  \node[font=\footnotesize,text=black!78,anchor=west,inner sep=0pt]
        at (0.14,1.90) {noisy latent $x_t$};
  \draw[flow] (1.79,2.58) -- (2.22,2.58);
  \node[draw=ditline,fill=ditfill,rounded corners=3pt,rotate=90,
        minimum width=2.80cm,minimum height=0.70cm,inner xsep=4pt,
        inner ysep=4pt,line width=0.75pt,font=\footnotesize,text=black!80]
        at (2.65,2.58) {frozen video DiT};
  \foreach \yy/\lbl/\cc in {3.36/{\vu}/black!80, 2.58/{\vc}/black!80, 1.80/{\vw}/conc} {
    \draw[flow] (3.09,\yy) -- (3.35,\yy);
    \node[font=\normalsize,text=\cc,anchor=west,inner sep=1pt] at (3.45,\yy) {$\lbl$};
  }
  \begin{scope}[shift={(2.32,0.20)}]
    \foreach \i in {0,...,3} \foreach \j in {0,...,3} {
      \ifnum\i=\j \fill[conc!85] (\i*0.17,0.51-\j*0.17) rectangle ++(0.15,0.15);
      \else \fill[black!8] (\i*0.17,0.51-\j*0.17) rectangle ++(0.15,0.15); \fi
    }
  \end{scope}
  \draw[conc!75,densely dotted,line width=0.85pt] (2.65,1.13) -- (2.65,0.90);
  \node[note,text=conc!80!black,align=left,anchor=west,
        text width=1.32cm,inner sep=1pt] at (3.15,0.57) {identity\\[-1pt]attention};

  \begin{scope}[xshift=0.20cm]
  \node[lab,text width=2.90cm,align=center] at (7.74,3.79) {frame-shared $Se$};
  \node[lab,text width=2.90cm,align=center] at (10.93,3.79) {frame-varying $Qe$};
  \foreach \yy/\lbl/\cc in {2.90/{\ecfg}/cfgc, 1.75/{\econ}/conc, 0.56/{\etrcg}/trcgc} {
    \node[font=\normalsize,text=\cc,anchor=east,inner sep=1pt] at (5.98,\yy+0.26) {$\lbl$};
    \node[font=\normalsize,text=black!55] at (6.26,\yy+0.26) {$=$};
    \node[font=\normalsize,text=black!55] at (9.34,\yy+0.26) {$+$};
  }
  \foreach \k in {0,...,3} {
    \sharedtile{6.58+\k*0.60}{2.90}{sharedc!75}{0.5}{0.45}{0.62}
    \sharedtile{6.58+\k*0.60}{1.75}{conc!45!sharedc!90}{0.58}{0.55}{0.8}
    \sharedtile{6.58+\k*0.60}{0.56}{sharedc!75}{0.5}{0.45}{0.62}
  }
  \foreach \k/\ax/\bx/\by in {0/0.22/0.24/0.22, 1/0.41/0.42/0.42, 2/0.60/0.60/0.61, 3/0.79/0.78/0.80} {
    \blobtile{9.77+\k*0.60}{2.90}{cfgc!70}{\ax}{0.5}{0.34}
    \blobtile{9.77+\k*0.60}{1.75}{conc}{\bx}{\by}{0.5}
    \blobtile{9.77+\k*0.60}{0.56}{trcgc!75}{\bx}{\by}{0.34}
  }
  \draw[black!22,dashed,line width=0.6pt] (5.02,1.40) -- (12.38,1.40);
  \node[note,text=cfgc!85!black] at (7.74,0.25) {from $\ecfg$};
  \node[note,text=conc!85!black] at (10.93,0.25) {direction from $\econ$};

  \begin{scope}[shift={(15.30,2.85)},scale=1.06]
    \fill[trcgc!7] (0,0) circle (1.0);
    \draw[black!30,line width=0.75pt] (0,0) circle (1.0);
    \draw[black!45,line width=0.6pt] (0,0) -- (218:1.0);
    \node[note,text=black!70] at (218:0.5) [above left=-1.5pt] {$\rcfg$};
    \draw[conc!50,dashed,line width=1.0pt] (28:1.0) -- (28:1.68);
    \draw[vec,conc] (0,0) -- (28:1.72);
    \draw[vec,cfgc] (0,0) -- (122:1.0);
    \draw[vec,trcgc,line width=1.9pt] (0,0) -- (28:1.0);
    \draw[trcgc,line width=0.95pt,-{Stealth[length=4pt,width=3.6pt]}] (113:0.52) arc (113:37:0.52);
    \fill[black!75] (0,0) circle (1.2pt);
    \node[font=\normalsize,text=cfgc,anchor=east,inner sep=1pt] at (122:1.08) {$\qcfg$};
    \node[font=\normalsize,text=conc,anchor=west,inner sep=1pt] at (28:1.76) {$\qcon$};
    \node[font=\normalsize,text=trcgc,anchor=north west,inner sep=1pt] at (12:1.04) {$\qtrcg$};
  \end{scope}
  \draw[flow] (12.22,0.77) -- (13.16,0.77);
  \node[font=\normalsize,text=black!85] at (15.90,1.34) {$\vtrcg=\vc+\etrcg$};
  \node[inner sep=0pt,draw=white,line width=0.6pt] at (13.885+0*1.35,0.64)
    {\includegraphics[width=1.28cm]{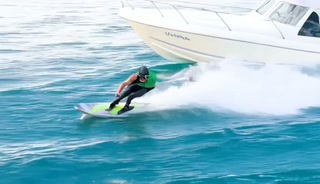}};
  \node[inner sep=0pt,draw=white,line width=0.6pt] at (13.885+1*1.35,0.64)
    {\includegraphics[width=1.28cm]{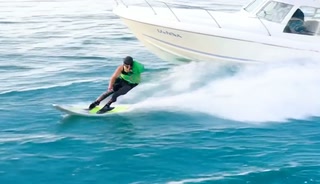}};
  \node[inner sep=0pt,draw=white,line width=0.6pt] at (13.885+2*1.35,0.64)
    {\includegraphics[width=1.28cm]{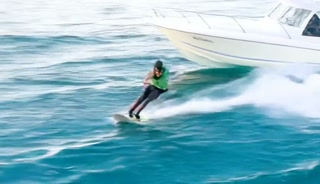}};
  \node[inner sep=0pt,draw=white,line width=0.6pt] at (13.885+3*1.35,0.64)
    {\includegraphics[width=1.28cm]{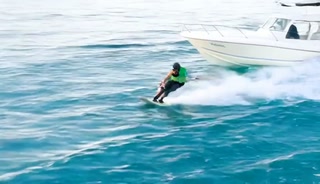}};
  \end{scope}
\end{tikzpicture}}}
  \caption{Overview of \trcg{} at one denoising step. \textbf{(a)}~The frozen
  video model is evaluated without the prompt, with the prompt, and with
  identity attention in a few layers, giving $\vu$, $\vc$ and $\vw$.
  \textbf{(b)}~Each guidance increment splits into a frame-shared component $Se$,
  identical in every frame, and a frame-varying component $Qe$. The additive
  proposal $\econ$ shifts the frame-shared component and changes the
  frame-varying magnitude. \trcg{} keeps CFG's frame-shared component and
  frame-varying magnitude, and takes the frame-varying direction from $\econ$.
  \textbf{(c)}~Inside the
  frame-varying subspace, \trcg{} rotates $\qcfg$ toward $\qcon$ and keeps its
  magnitude $\rcfg$, so the frame-varying component does not grow with the contrast weight.}
  \label{fig:geometry}
\end{figure}

\section{Temporally Rotated Contrast Guidance}
\label{sec:method}

\subsection{Constrained projection and closed form}
We use CFG as the reference: the final increment $e$ should keep CFG's
frame-shared component and frame-varying magnitude, which are set by the tuned
CFG scale, while the contrast changes only the frame-varying direction.
Appendix~\ref{app:canonical} shows that these are the natural quantities to
preserve if the frame-varying magnitude should not depend on the ordering of
frames or on the coordinates used for channels and pixels. The increments that
satisfy both constraints form the set
\begin{equation}
  \Mset(\ecfg)
  =\bigl\{e\in\Vspace:\ Se=S\ecfg,\ \norm{Qe}=\norm{Q\ecfg}\bigr\}.
  \label{eq:manifold}
\end{equation}
We treat the additive increment $\econ$ as a proposal and choose the
member of this set closest to it,
\begin{equation}
  \etrcg\in\argmin_{e\in\Mset(\ecfg)}\;\norm{e-\econ}^{2}.
  \label{eq:projection-problem}
\end{equation}

\begin{theorem}[Closed form]
\label{thm:projection}
Let $\qcfg=Q\ecfg$, $\qcon=Q\econ$ and $\rcfg=\norm{\qcfg}$. If $\rcfg>0$ and $\qcon\neq0$,
Problem~\eqref{eq:projection-problem} has the unique solution
\begin{equation}
  \boxed{\;\etrcg=S\ecfg+\rcfg\,\frac{\qcon}{\norm{\qcon}},\qquad
  \vtrcg=\vc+\etrcg.\;}
  \label{eq:tipag}
\end{equation}
If $\rcfg=0$, the only feasible increment is $S\ecfg$. If $\qcon=0$, every feasible
increment is equally close to the proposal.
\end{theorem}

Equation~\eqref{eq:tipag} is our method. It keeps CFG's frame-shared
component $S\ecfg$, takes the frame-varying direction $\qcon/\norm{\qcon}$
from the proposal, and gives it CFG's frame-varying magnitude $\rcfg$. If $\qcon$ is numerically zero we return CFG. If the
contrast carries no signal, for example $\vw=\vc$ or $\lambda=0$, then $\qcon=\qcfg$ and
$\vtrcg=\vcfg$ (Appendix~\ref{app:operator}). Figure~\ref{fig:geometry} shows
the construction.

\subsection{Algorithm and cost}
\label{sec:algorithm}

\begin{algorithm}[t]
  \caption{\trcg{} at a single denoising step.}
  \label{alg:tipag}
  \begin{enumerate}
    \item[] \textbf{Input:} latent $x_t$, prompt $c$, CFG scale $w$, contrast weight
      $\lambda$, weakened layers $\Lset$, frozen network $f$, guard
      $\varepsilon$.
    \item Evaluate $\vu=f(x_t,t,\varnothing)$ and $\vc=f(x_t,t,c)$.
    \item Set $\vcfg=\vu+w(\vc-\vu)$. If $t$ lies outside the contrast's
      active window, \textbf{return} $\vcfg$.
    \item Evaluate $\vw=f^{\mathrm{weak}(\Lset)}(x_t,t,c)$ and set
      $\econ=(\vcfg-\vc)+\lambda(\vc-\vw)$.
    \item Compute $\qcfg=Q(\vcfg-\vc)$ and $\qcon=Q\econ$ per sample, in float32.
    \item \textbf{Return}
      \[
        \begin{cases}
          \vc+S(\vcfg-\vc)
            +\dfrac{\norm{\qcfg}}{\norm{\qcon}}\,\qcon,
            & \text{if }\norm{\qcon}>\varepsilon\max(\norm{\qcfg},1),\\[3pt]
          \vcfg, & \text{otherwise}.
        \end{cases}
      \]
  \end{enumerate}
\end{algorithm}

\trcg{} changes only how the denoiser predictions are combined, while the
sampling schedule remains unchanged. It uses the same denoiser forward
evaluations as additive contrast guidance: the conditional and unconditional
CFG evaluations, together with one weakened conditional evaluation when contrast
is applied. Algorithm~\ref{alg:tipag} summarizes the per-step update, and
Table~\ref{tab:operators} compares the extra hyperparameters and forward
evaluations of \trcg{} with those of other guidance rules.

\begin{table}[t]
  \centering
  \caption{Comparison of guidance rules. The ``Constrains'' column identifies
what each rule controls beyond CFG extrapolation. The final column
reports the maximum number of denoiser forward passes per step.}
  \label{tab:operators}
  \small
  \resizebox{\textwidth}{!}{%
  \begin{tabular}{llllc}
    \toprule
    Rule & Second signal & Constrains & New scalars & Forward evals \\
    \midrule
    CFG~\citep{ho2022classifierfree} & --- & --- & $w$ & 2 \\
    CFG rescale~\citep{lin2024rescale} & --- & std.\ of the guided prediction & $\phi$ & 2 \\
    APG~\citep{sadat2025apg} & --- & parallel part and norm of the update & $\eta,\beta,r_{\mathrm{n}}$ & 2 \\
    TCFG~\citep{kwon2025tcfg} & --- & tangential part of $\vu$ & --- & 2 \\
    CFG-Zero$^\star$~\citep{fan2025cfgzero} & --- & scale of $\vu$; first steps & $k$ & 2 \\
    PAG~\citep{ahn2024pag} & weakened copy & --- & $\lambda$ & 3 \\
    STG-A~\citep{hyung2025stg} & weakened copy & std.\ of the guided prediction & $\lambda$, rescale & 3 \\
    \trcgtable{} & weakened copy & frame-shared component and frame-varying magnitude & none & 3 \\
    \bottomrule
  \end{tabular}}
\end{table}

\section{Theoretical Properties}
\label{sec:theory}

This section gives the main properties of \trcg{}. All results are at a
single denoising step, where CFG, additive contrast guidance and \trcg{} use
the same predictions $\vc$, $\vu$ and $\vw$.
Section~\ref{sec:theory-rotation} shows that \trcg{} stays close to CFG, and
Section~\ref{sec:theory-when} gives the condition under which it improves over
both. The proofs are in
Appendix~\ref{app:proofs}, and Appendix~\ref{app:further} adds a bound for whole
sampling trajectories.

\subsection{Rotation without amplification}
\label{sec:theory-rotation}

\begin{proposition}[Rotation without amplification]
\label{prop:rotation}
Assume $\qcfg\neq0$ and $\qcon\neq0$, and let
$\theta=\angg(\qcfg,\qcon)\in[0,\pi]$. Then \trcg{} rotates CFG's
frame-varying component by $\theta$ without changing its magnitude, and
\begin{equation}
  \norm{\vtrcg-\vcfg}=2\rcfg\sin(\theta/2)\;\leq\;2\rcfg. \label{eq:chord}
\end{equation}
\end{proposition}

Since the two frame-varying components have the same magnitude $\rcfg$, they
are at most $2\rcfg$ apart, so \trcg{} cannot move arbitrarily far from CFG for
any contrast weight. If $g_\perp\neq0$, $\theta$ increases strictly with
$\lambda$ toward a limit below $\pi$ (Proposition~\ref{prop:lambda}): the
contrast weight controls how far the direction rotates, but not the magnitude.

The next corollary shows that simply lowering $\lambda$ in additive contrast guidance
cannot reproduce \trcg{}.

\begin{corollary}[Small-$\lambda$ comparison with additive guidance]
\label{cor:tangent}
Assume $\rcfg>0$ and fix $0\leq\gamma<1$. Uniformly over fixed denoising steps with
$\lambda\norm{g}\leq\gamma \rcfg$,
\begin{equation}
  \vtrcg=\vcfg+\lambda g_\perp+O\!\left(\lambda^{2}\norm{g}^{2}/\rcfg\right).
  \label{eq:tangent}
\end{equation}
\end{corollary}

For a small contrast, \trcg{} thus adds only the new-direction term
$\lambda g_\perp$ of Equation~\eqref{eq:pag-split}, whereas additive contrast
guidance also adds the shift $\lambda s$ and the rescaling $\lambda
c_\parallel\qcfg$; lowering $\lambda$ shrinks all three terms together.
Changing the CFG scale is not a substitute either: it only rescales $\qcfg$
and cannot create a new direction.

\subsection{Conditions for Guidance Error Reduction}
\label{sec:theory-when}

\trcg{} improves over CFG when the contrast gives a better frame-varying
direction, and over additive contrast guidance when CFG gives a better
frame-varying magnitude. Neither condition requires the weakened copy to be a
better denoiser.

To state this, let $\qstar\in\range(Q)$ be the ideal but unobserved
frame-varying component at this denoising step. Let
$\alpha=\angg(\qcfg,\qstar)$ measure how close CFG's direction is to $\qstar$, and
let $\beta=\angg(\qcon,\qstar)$ measure how close the proposal's
direction is to $\qstar$.

\begin{theorem}[When the contrast direction helps]
\label{thm:risk}
Assume $\qcfg\neq0$ and $\qcon\neq0$. Let $r_\star=\norm{\qstar}>0$,
$\rho=\norm{\qcon}$, $\qtrcg=\rcfg\,\qcon/\rho$ be \trcg's
frame-varying component, and $r_\beta=r_\star\cos\beta$ be the signed length
of $\qstar$ along $\qcon$. Then
\begin{align}
  \norm{\qtrcg-\qstar}\leq\norm{\qcfg-\qstar}
    &\iff \beta\leq\alpha, \label{eq:dominate-cfg}\\
  \norm{\qtrcg-\qstar}\leq\norm{\qcon-\qstar}
    &\iff \abs{\rcfg-r_\beta}\leq\abs{\rho-r_\beta}. \label{eq:dominate-pag}
\end{align}
\end{theorem}

The first condition requires improved directional alignment with $\qstar$.
The second requires CFG's radius to be closer to the signed projection
$r_\beta$ than the proposal's radius.

\section{Experiments}

We evaluate \trcg{} on three pretrained text-to-video models and compare it
with five inference-time guidance rules. Within each backbone, all methods use
the same model weights, sampler and number of steps.

\subsection{Experimental Setup}
\label{sec:setup}

\paragraph{Models and sampling.}
We evaluate \trcg{} on \BackboneA{}~\citep{wan2025},
\BackboneB{}~\citep{hunyuan2025hv15} and
\BackboneC{}~\citep{yang2025cogvideox}, spanning 1.3B to 8.3B parameters
and different latent video architectures. All models are frozen. Within each
backbone, methods share the checkpoint, sampler, number of steps and negative
prompt. We use the recommended sampling configuration for HunyuanVideo and
CogVideoX, and \FramesA{} frames, \StepsA{} steps and CFG scale
\CfgScaleA{} for Wan. Full configurations are in
Appendix~\ref{app:protocol}.

\paragraph{Prompts and paired generation.}
Tables~\ref{tab:quality} and~\ref{tab:vbench} use the same evaluation set of
\NumPrompts{} distinct prompts from the VBench video-quality prompt lists.
We generate three seeds per prompt on Wan and one on each larger model,
yielding 5{,}868, 1{,}956 and 1{,}956 videos, respectively, across six guidance
methods. Methods start from identical initial noise for each prompt and seed.
Guidance settings are fixed before generating the evaluation videos.

\paragraph{Baselines and implementation.}
We compare against CFG~\citep{ho2022classifierfree},
PAG~\citep{ahn2024pag}, TCFG~\citep{kwon2025tcfg},
CFG-Zero$^\star$~\citep{fan2025cfgzero} and the attention-skip variant of
STG~\citep{hyung2025stg} (STG-A). PAG and \trcg{} use identical weakened
layers, contrast weight \PagScale{} and active window \PagWindow{}; only the
combination rule changes. Layer sets are transferred by relative depth,
without per-model tuning. Method-specific settings, including TCFG's
effective-scale difference on the larger backbones, are given in
Appendix~\ref{app:protocol}.

\paragraph{Metrics.}
\label{sec:validity}
Table~\ref{tab:quality} reports five VideoScore v1.1 axes
\citep{he2024videoscore}, VQAScore~\citep{lin2024vqascore} and frame--text
CLIP similarity~\citep{radford2021clip}. VS-5 averages the five VideoScore
axes and is excluded from metric counts. Table~\ref{tab:vbench} reports
seven official VBench dimensions~\citep{huang2024vbench}; overall consistency
measures video--text alignment with ViCLIP, rather than an aggregate VBench
score. Each VBench dimension uses its official prompt subset (72--93 prompts),
and the learned metrics use all \NumPrompts{} prompts. We interpret consistency
and dynamic degree together. Appendix~\ref{app:complete-results} reports supplementary measurements of
visual consistency and motion in decoded videos.

\paragraph{Reporting.}
\label{sec:stats}
Scores are averaged over seeds within each prompt and then across the
applicable prompt set. Comparisons use matched prompts and noise draws;
metric counts and mean ranks are descriptive summaries of the reported
means.

\subsection{Main Results}
\label{sec:results}

\begin{figure}[p]
  \begin{minipage}{\textwidth}
    \centering
    \sixrulepair{\includegraphics[width=0.44\textwidth]{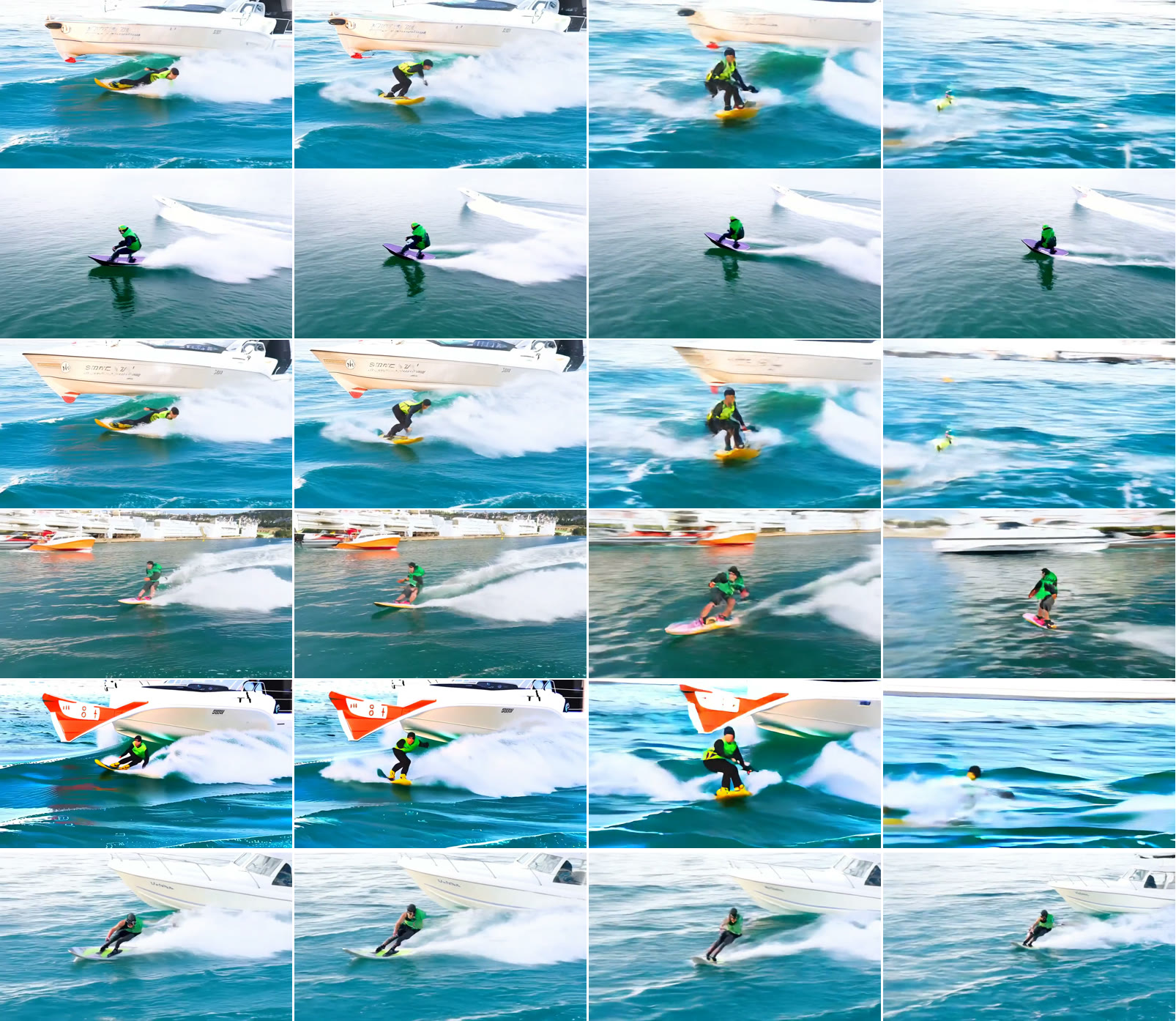}}
      {\includegraphics[width=0.44\textwidth]{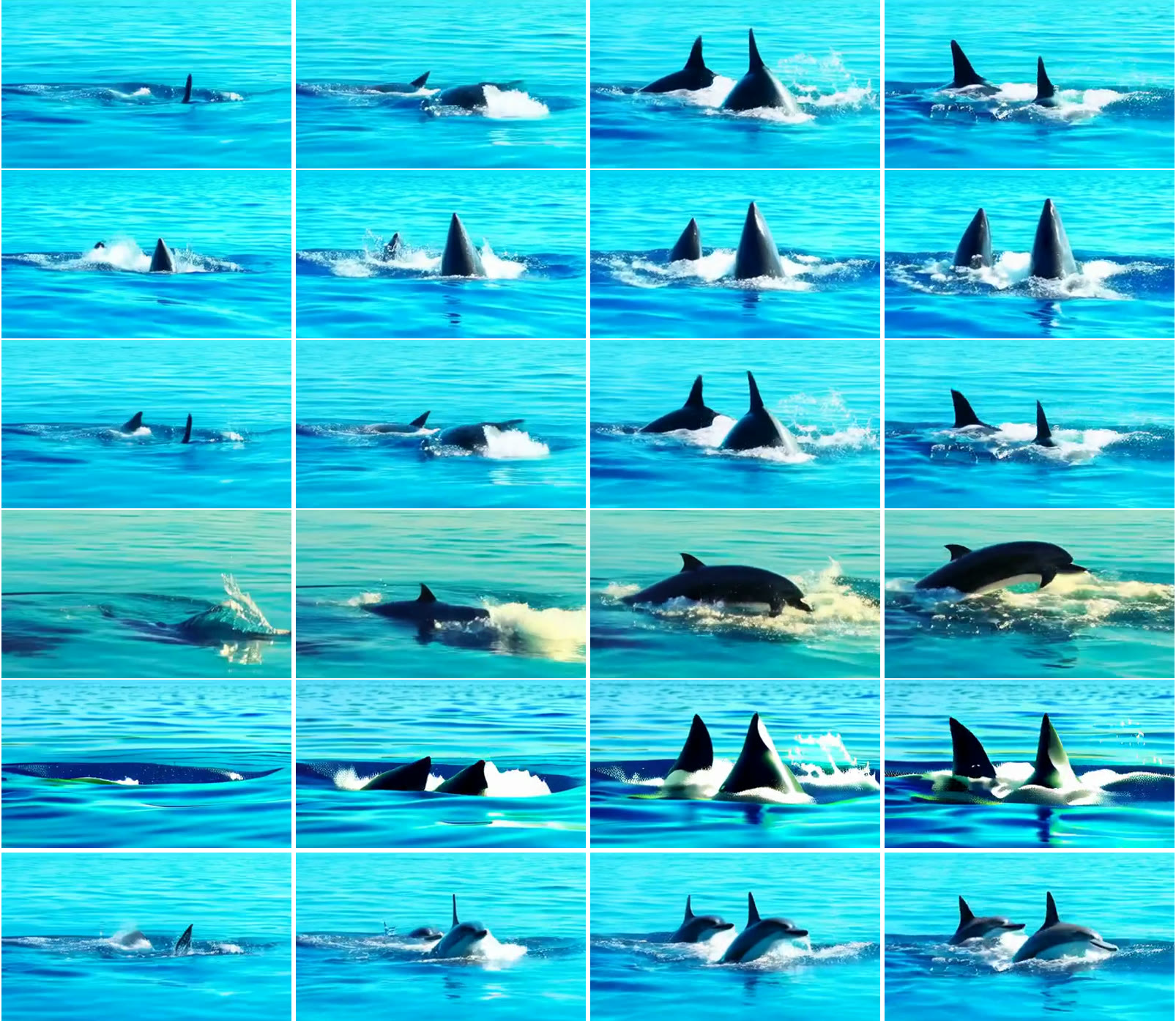}}
      {(a) Wakeboarder}{(b) Two dolphins}
      {\gbox{5}{3}{0.40}{0.22}{0.68}{0.66}
       \gbox[hlbad]{0}{3}{0.57}{0.10}{0.98}{0.42}
       \gbox[hlbad]{0}{3}{0.10}{0.40}{0.32}{0.78}
       \gbox[hlbad]{1}{3}{0.62}{0.07}{0.985}{0.36}
       \gbox[hlbad]{2}{3}{0.57}{0.10}{0.98}{0.42}
       \gbox[hlbad]{3}{1}{0.12}{0.11}{0.40}{0.28}
       \gbox[hlbad]{4}{3}{0.24}{0.46}{0.51}{0.79}}
      {\gbox{5}{2}{0.20}{0.15}{0.82}{0.72}
       \gbox{5}{3}{0.18}{0.15}{0.86}{0.72}
       \gbox[hlbad]{0}{2}{0.14}{0.13}{0.73}{0.73}
       \gbox[hlbad]{0}{3}{0.19}{0.19}{0.62}{0.69}
       \gbox[hlbad]{1}{2}{0.22}{0.16}{0.70}{0.70}
       \gbox[hlbad]{1}{3}{0.20}{0.145}{0.70}{0.70}
       \gbox[hlbad]{2}{2}{0.135}{0.145}{0.72}{0.735}
       \gbox[hlbad]{2}{3}{0.185}{0.24}{0.66}{0.72}
       \gbox[hlbad]{3}{2}{0.08}{0.22}{0.80}{0.68}
       \gbox[hlbad]{3}{3}{0.085}{0.165}{0.73}{0.57}
       \gbox[hlbad]{4}{2}{0.235}{0.175}{0.775}{0.755}
       \gbox[hlbad]{4}{3}{0.18}{0.175}{0.71}{0.75}}
    \captionsetup{font=qualcompact}
    \caption{Matched-prompt comparisons on \BackboneA{}. Green boxes highlight preserved
prompt details. Dashed red boxes highlight visible errors.
    \textbf{(a)}~\emph{``A wakeboarder in a green vest leans back and carves out of the foamy wake behind a white speedboat''}
    (seed 314159). Baselines omit or recolor the boat, and the STG
    rider falls into the water. \trcg{} \textbf{\textit{keeps the rider, boat
    and spray through frame 32}}.
    \textbf{(b)}~\emph{``Two dolphins leap out of the blue ocean side by side and
    dive back in, water splashing, bright daylight''} (seed 271828, central crop).
    Baselines show only fin-like shapes or a single leaping dolphin.
    \trcg{} \textbf{\textit{shows two dolphins leaping side by side}}.}
    \label{fig:qual-identity}
  \end{minipage}
  \par\vspace{2.2em}
  \begin{minipage}{\textwidth}
    \centering
    \sixrulepair{\includegraphics[width=0.44\textwidth]{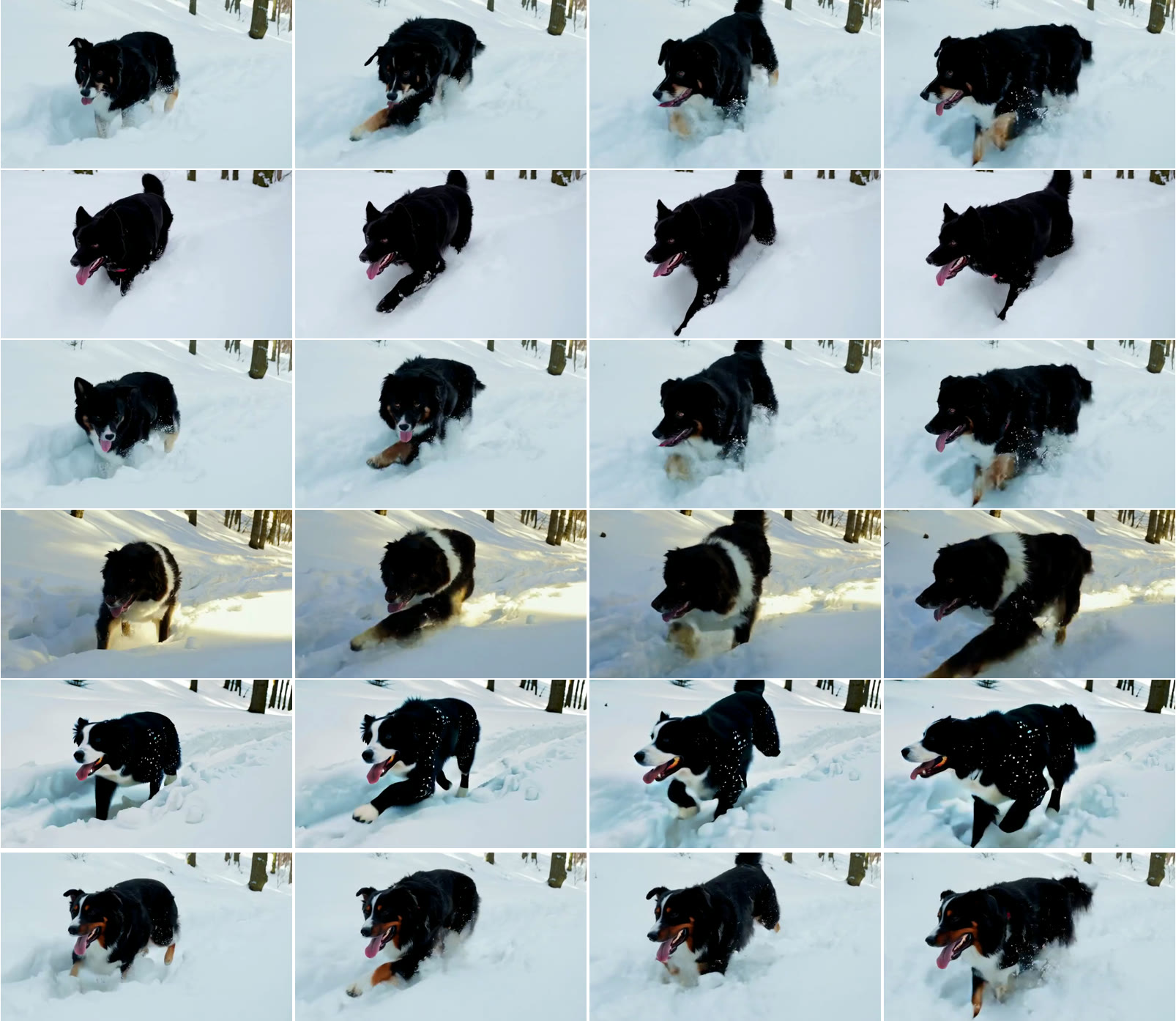}}
      {\includegraphics[width=0.44\textwidth]{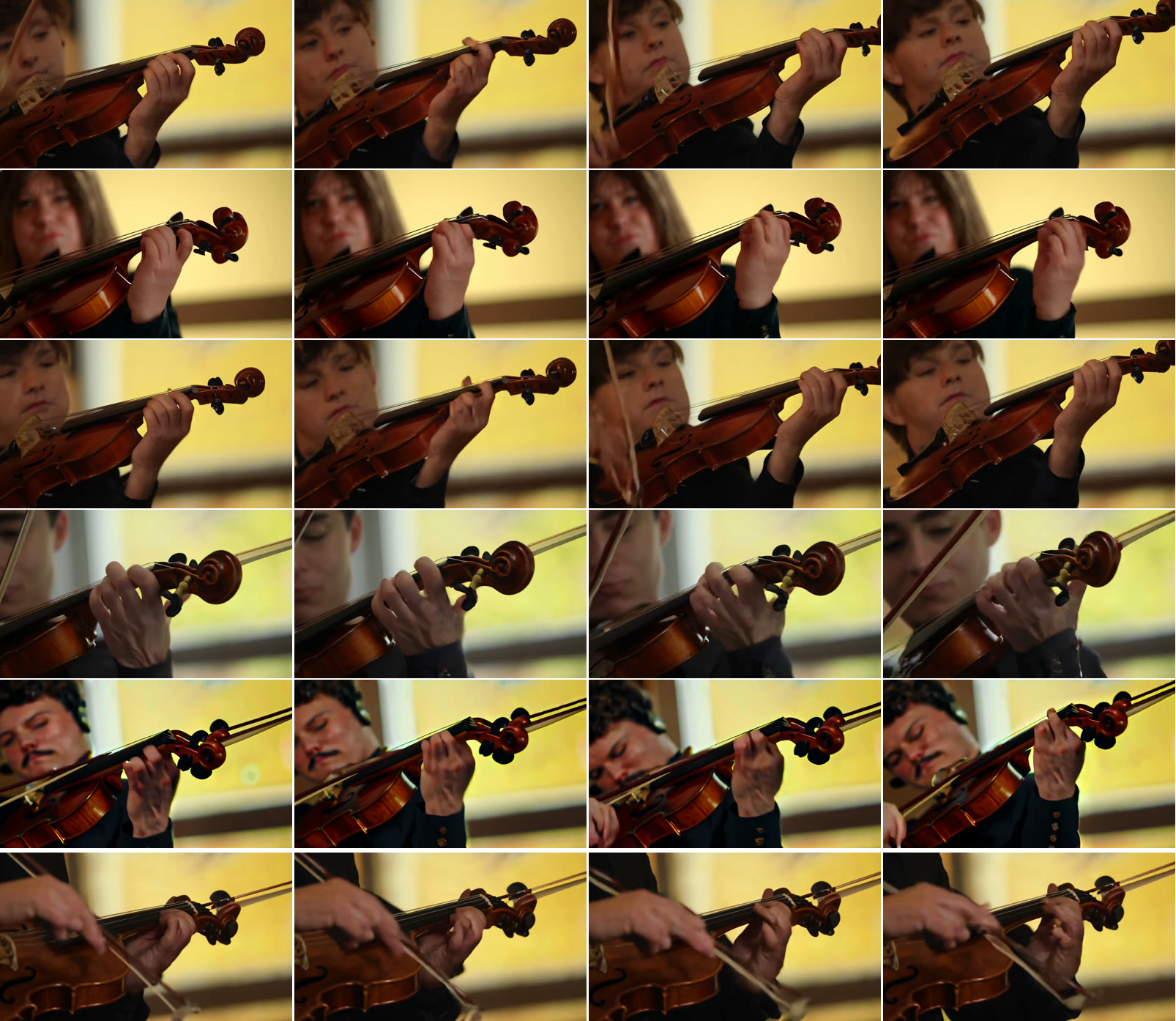}}
      {(a) Bernese mountain dog}{(b) Violinist}
      {\gbox{5}{2}{0.12}{0.02}{0.58}{0.80}
       \gbox{5}{3}{0.10}{0.05}{0.55}{0.85}
       \gbox[hlbad]{0}{3}{0.105}{0.18}{0.445}{0.72}
       \gbox[hlbad]{1}{3}{0.123}{0.165}{0.485}{0.73}
       \gbox[hlbad]{2}{3}{0.115}{0.185}{0.455}{0.69}
       \gbox[hlbad]{3}{3}{0.09}{0.17}{0.44}{0.70}
       \gbox[hlbad]{4}{3}{0.05}{0.17}{0.435}{0.64}}
      {\gbox{5}{3}{0.035}{0.15}{0.40}{0.61}
       \gbox{5}{3}{0.50}{0.20}{0.705}{0.82}}
    \caption{Attributes and actions, same layout as
    Figure~\ref{fig:qual-identity}. \textbf{(a)}~\emph{``A Bernese mountain dog with rust-colored cheeks and a white chest bounds toward the camera through fresh snow''} (seed 271828,
    cropped). Rust-colored cheek markings are absent or faint in the boxed
    baseline frames. \trcg{} \textbf{\textit{keeps the rust-colored cheeks
    and white chest}}.
    \textbf{(b)}~\emph{``Close-up of a violinist drawing the bow across the strings, with both hands in view''} (seed 271828). The bowing hand is often out of view in the baseline examples. \trcg{} \textbf{\textit{shows both hands}} clearly in the same frame, with one holding the bow and the other on the fingerboard.}
    \label{fig:qual-attribute}
  \end{minipage}
\end{figure}

Tables~\ref{tab:quality} and~\ref{tab:vbench} report all six methods on the
same evaluation videos. Figures~\ref{fig:qual-identity}
and~\ref{fig:qual-attribute} show qualitative comparisons on \BackboneA{},
and Appendix~\ref{app:qualitative} gives more qualitative examples.

\begin{table}[!tp]
  \begin{minipage}{\textwidth}
    \centering
    \captionsetup{font=footnotesize}
    \caption{Mean learned quality and alignment scores on the
    \NumPrompts{}-prompt evaluation set; higher is better. VS-5 averages the five
    displayed VideoScore axes and is excluded from metric counts.
    \textbf{Bold} and \underline{underline} mark the best and second-best
    displayed means within each backbone; ties share the same formatting.}
    \label{tab:quality}
    \fontsize{8.5}{9.5}\selectfont
    \renewcommand{\arraystretch}{0.98}
    \setlength{\tabcolsep}{3.0pt}
    \begin{tabular}{lrrrrrrrr}
      \toprule
      Method & VS visual & VS temporal & VS dynamic & VS align.\ & VS factual
             & VS-5 & VQAScore & CLIP \\
      \midrule
      \multicolumn{9}{l}{\emph{\BackboneA{}}}\\
      CFG & 3.1153 & 3.0132 & 3.2507 & 3.0100 & 3.0059 & 3.0790 & \underline{0.6268} & 0.2720 \\
      PAG & 2.9265 & 2.8047 & 2.8978 & 2.7566 & 2.7074 & 2.8186 & 0.6028 & 0.2739 \\
      TCFG & 3.1361 & 3.0152 & 3.2313 & 3.0638 & 2.9980 & 3.0889 & 0.6257 & \underline{0.2741} \\
      CFG-Zero$^\star$ & \underline{3.1883} & \underline{3.0336} & \textbf{3.3173} & \textbf{3.0836} & \underline{3.0136} & \underline{3.1273} & 0.6074 & 0.2712 \\
      STG-A & 2.7204 & 2.3787 & 2.9719 & 2.7361 & 2.3384 & 2.6291 & 0.6001 & 0.2691 \\
      \trcgtable{} & \textbf{3.1973} & \textbf{3.0401} & \underline{3.3153} & \underline{3.0757} & \textbf{3.0927} & \textbf{3.1442} & \textbf{0.6324} & \textbf{0.2748} \\
      \addlinespace
      \multicolumn{9}{l}{\emph{\BackboneB{}}}\\
      CFG & 2.9008 & 2.6732 & 3.1097 & 2.8310 & 2.6073 & 2.8244 & 0.7654 & 0.2907 \\
      PAG & 2.9122 & 2.6906 & 3.0865 & 2.8208 & 2.6127 & 2.8246 & 0.7520 & 0.2930 \\
      TCFG & \textbf{2.9279} & \underline{2.7449} & 3.1001 & \underline{2.8590} & \textbf{2.6954} & \underline{2.8655} & 0.7723 & 0.2913 \\
      CFG-Zero$^\star$ & 2.9250 & 2.7438 & 3.1185 & 2.8339 & \underline{2.6740} & 2.8590 & 0.7766 & \textbf{0.2954} \\
      STG-A & 2.9250 & 2.7370 & \textbf{3.1435} & 2.8515 & 2.6316 & 2.8577 & \underline{0.7808} & 0.2910 \\
      \trcgtable{} & \underline{2.9260} & \textbf{2.7487} & \underline{3.1289} & \textbf{2.8687} & 2.6695 & \textbf{2.8684} & \textbf{0.7840} & \underline{0.2948} \\
      \addlinespace
      \multicolumn{9}{l}{\emph{\BackboneC{}}}\\
      CFG & 3.1004 & 3.1047 & 2.9525 & \underline{2.9762} & 3.1056 & 3.0479 & \underline{0.7489} & 0.2883 \\
      PAG & 2.8530 & 2.8534 & 2.5310 & 2.3982 & 2.8294 & 2.6930 & 0.5790 & 0.2781 \\
      TCFG & 3.1260 & 3.1377 & 3.0047 & 2.9258 & 3.1161 & 3.0621 & 0.7384 & 0.2936 \\
      CFG-Zero$^\star$ & 2.9882 & 3.0270 & 2.7432 & 2.7551 & 2.9911 & 2.9009 & 0.7304 & 0.2923 \\
      STG-A & \underline{3.1408} & \textbf{3.1766} & \textbf{3.0391} & \textbf{3.0674} & \underline{3.1213} & \textbf{3.1090} & \textbf{0.7592} & \underline{0.2941} \\
      \trcgtable{} & \textbf{3.1572} & \underline{3.1449} & \underline{3.0305} & 2.9393 & \textbf{3.1388} & \underline{3.0821} & 0.7465 & \textbf{0.2977} \\
      \bottomrule
    \end{tabular}
  \end{minipage}
  \par\vspace{1.5em}
  \begin{minipage}{\textwidth}
    \centering
    \captionsetup{font=footnotesize}
    \caption{Mean VBench v1 scores on the same evaluation videos as
    Table~\ref{tab:quality}, using each dimension's official prompt subset;
    higher is better. Best and second-best values are marked as in
    Table~\ref{tab:quality}. VBench and VideoScore dynamic degree use different
    evaluators and are not directly comparable.}
    \label{tab:vbench}
    \fontsize{8.5}{9.5}\selectfont
    \renewcommand{\arraystretch}{0.94}
    \setlength{\tabcolsep}{2.5pt}
    \begin{tabular}{lrrrrrrr}
      \toprule
      Method & Subject & Background & Flicker & Smoothness & Dynamic & Aesthetic & \shortstack{Overall\\consistency} \\
      \midrule
      \multicolumn{8}{l}{\emph{\BackboneA{}}}\\
      CFG & 0.9253 & 0.9254 & 0.9670 & 0.9587 & 0.8472 & 0.5618 & 0.2179 \\
      PAG & \underline{0.9468} & \textbf{0.9507} & 0.9823 & \underline{0.9707} & 0.8333 & 0.5708 & 0.2138 \\
      TCFG & 0.9253 & 0.9449 & \underline{0.9870} & 0.9688 & 0.8889 & 0.5739 & \underline{0.2246} \\
      CFG-Zero$^\star$ & 0.9262 & 0.9400 & 0.9795 & 0.9703 & \textbf{0.9120} & 0.5676 & 0.2245 \\
      STG-A & 0.9211 & 0.9478 & 0.9832 & 0.9595 & \underline{0.8981} & \underline{0.5741} & 0.2160 \\
      \trcgtable{} & \textbf{0.9483} & \underline{0.9480} & \textbf{0.9876} & \textbf{0.9711} & 0.8796 & \textbf{0.5777} & \textbf{0.2254} \\
      \addlinespace
      \multicolumn{8}{l}{\emph{\BackboneB{}}}\\
      CFG & \underline{0.9316} & 0.9387 & 0.9605 & 0.9802 & 0.8056 & 0.5110 & 0.2323 \\
      PAG & 0.9279 & \underline{0.9392} & 0.9583 & 0.9888 & \underline{0.8333} & 0.5090 & 0.2288 \\
      TCFG & 0.9298 & 0.9370 & \textbf{0.9625} & 0.9887 & 0.8056 & 0.5039 & 0.2341 \\
      CFG-Zero$^\star$ & 0.9314 & 0.9348 & 0.9604 & \underline{0.9895} & \textbf{0.8611} & \underline{0.5128} & \underline{0.2345} \\
      STG-A & 0.9145 & 0.9278 & 0.9489 & 0.9866 & \textbf{0.8611} & 0.5065 & 0.2331 \\
      \trcgtable{} & \textbf{0.9325} & \textbf{0.9420} & \underline{0.9613} & \textbf{0.9896} & \textbf{0.8611} & \textbf{0.5132} & \textbf{0.2347} \\
      \addlinespace
      \multicolumn{8}{l}{\emph{\BackboneC{}}}\\
      CFG & 0.9505 & 0.9606 & 0.9618 & 0.9666 & \underline{0.4028} & 0.5889 & 0.2252 \\
      PAG & 0.9483 & 0.9668 & 0.9511 & 0.9567 & 0.3611 & 0.5306 & 0.2036 \\
      TCFG & 0.9531 & 0.9686 & 0.9646 & 0.9725 & 0.3889 & 0.5971 & \underline{0.2540} \\
      CFG-Zero$^\star$ & 0.9562 & \textbf{0.9777} & \underline{0.9702} & \textbf{0.9763} & 0.0833 & 0.5905 & 0.2518 \\
      STG-A & \underline{0.9566} & 0.9707 & 0.9701 & 0.9723 & 0.3611 & \textbf{0.6045} & \textbf{0.2625} \\
      \trcgtable{} & \textbf{0.9585} & \underline{0.9711} & \textbf{0.9710} & \underline{0.9750} & \textbf{0.4306} & \underline{0.5990} & 0.2530 \\
      \bottomrule
    \end{tabular}
  \end{minipage}
\end{table}

\paragraph{Comparison with PAG.}
PAG and \trcg{} use the same weakened model, contrast weight and initial noise,
and differ in how the contrast is added to CFG. \trcg{} scores better
than PAG on 13 of 14 metrics on Wan and on all 14 on HunyuanVideo and
CogVideoX. The only exception is slightly lower background consistency on
Wan. \trcg{} also has higher scores on both dynamic-degree metrics.
On Wan and CogVideoX, PAG has a lower dynamic degree than CFG, while
\trcg{} has a higher one. PAG also has worse text alignment
on CogVideoX, lowering VQAScore from 0.7489 for CFG to 0.5790, while \trcg{}
stays close to CFG at 0.7465. This suggests that the contrast itself is useful
and that PAG's problem is how it adds the contrast to CFG.

\paragraph{Comparison with CFG.}
\trcg{} improves consistency and motion at the same time. It scores higher
than CFG on all 14 metrics on Wan and HunyuanVideo, including the seven VBench
metrics. On Wan, for example, subject consistency rises from 0.9253 to 0.9483
while dynamic degree also rises from 0.8472 to 0.8796. On CogVideoX, \trcg{}
scores higher on 12 of 14 metrics. The two exceptions are both
text-alignment scores: VideoScore alignment and VQAScore are slightly lower
than CFG's (2.9393 vs.\ 2.9762 and 0.7465 vs.\ 0.7489). However, two other alignment
scores, CLIP and VBench overall consistency are higher.

\paragraph{Comparison with other guidance rules.}
With equal weight for the four metric families, \trcg{} ranks first on Wan
and HunyuanVideo and second to STG-A on CogVideoX
(Table~\ref{tab:rank-family}). No method is best on every metric,
and consistency alone can be misleading: on CogVideoX, CFG-Zero$^\star$ has
the best background consistency and smoothness, but its dynamic degree is only
0.0833, compared with 0.4306 for \trcg{}.

\subsection{Analysis}
\label{sec:ablation}

\paragraph{Ablation of the two constraints.}
\trcg{} preserves CFG's frame-shared component and frame-varying magnitude.
We evaluate each constraint on \DevPrompts{} Wan~2.1 development prompts
with three seeds per prompt (Table~\ref{tab:ablation}). \mocg{} relaxes the
constraint on the frame-shared component, while \iocg{} relaxes the constraint
on the frame-varying magnitude. Both variants improve VBench subject
consistency over CFG. However, the full \trcg{} rule achieves the highest VideoScore
visual quality.

\paragraph{Computational cost.}
Like PAG, \trcg{} evaluates the weakened model only in the window
\PagWindow{}, so it needs at most \BranchMaxA{} denoiser evaluations on Wan,
compared with \BranchA{} for CFG (Table~\ref{tab:cost}). Generation time
increases by 7.3\%, 8.5\% and 8.2\% over CFG on Wan, HunyuanVideo and
CogVideoX. STG-A evaluates its extra branch at every step and adds 45--48\%
(Table~\ref{tab:runtime}).

\subsection{Limitations and Future Work}
\label{sec:limitations}

Our experiments cover three text-to-video models and use automated metrics; a
human preference study would complement them. We use one set of weakened
layers per model, together with PAG's default
contrast weight, so tuning these choices for \trcg{} may give further gains. \trcg{} is designed
to refine CFG so it assumes a CFG scale above one. Finally, the
projection applies to any contrast, and extending it to other weakening
schemes is a promising next step.

\section{Conclusion}

Contrast guidance can improve video generation, but adding it to CFG changes
both the direction and the magnitude of the guidance across frames, which may
cause flicker or near-static videos. We proposed \trcg{}, which takes only the
frame-varying direction from contrast guidance and keeps CFG's frame-shared
component and frame-varying magnitude. Our analysis shows that \trcg{} has a
closed form, always stays within a bounded distance of CFG, and improves over
CFG whenever the contrast gives a better direction. On three text-to-video
models, \trcg{} improves both temporal consistency and motion over CFG and
outperforms additive contrast guidance on most metrics, at only 7--9\%
extra generation time. A natural next step is to apply the same rule to other
contrasts, such as skipped layers or smaller models.

\FloatBarrier
{\small
\bibliographystyle{plainnat}
\bibliography{references}
}

\clearpage
\appendix

This appendix gives the proofs, implementation details and supplementary
results for \trcg{}. Tables~\ref{tab:quality} and~\ref{tab:vbench} use the
same main evaluation set.

\section{Proofs of the Main Results}
\label{app:proofs}

All statements compare predictions at one fixed latent and timestep in exact
arithmetic. Write $S$ for the temporal-mean projector, $Q=\Id-S$,
$\qcfg=Q\ecfg$, $\qcon=Q\econ$ and $\rcfg=\norm{\qcfg}$. The guidance
increment is $e=v-\vc$.

\paragraph{Frame disagreement (Lemma~\ref{lem:dispersion}).}
Treat each frame $e_i$ as a channel--space vector and let
$\bar e=T^{-1}\sum_i e_i$. Expanding squared distances gives
\begin{equation*}
  \sum_{i,j}\norm{e_i-e_j}^{2}
  =2T\sum_i\norm{e_i}^{2}-2T^2\norm{\bar e}^{2}
  =2T\sum_i\norm{e_i-\bar e}^{2}
  =2T\norm{Qe}^{2}.
\end{equation*}
Rearranging yields Equation~\eqref{eq:dispersion}. \qed

\paragraph{Constrained projection (Theorem~\ref{thm:projection}).}
Every feasible increment is $e=S\ecfg+z$, where $z\in\range(Q)$ and
$\norm{z}=\rcfg$. Orthogonality gives
\begin{align*}
  \norm{e-\econ}^{2}
  &=\norm{S\ecfg-S\econ}^{2}+\norm{z-\qcon}^{2}\\
  &=\norm{S\ecfg-S\econ}^{2}+\rcfg^{2}+\norm{\qcon}^{2}
    -2\inner{z}{\qcon}.
\end{align*}
Only the inner product depends on $z$. For nonzero norms, Cauchy--Schwarz gives
the unique solution
\begin{equation*}
  z=\rcfg\frac{\qcon}{\norm{\qcon}}.
\end{equation*}
If $\rcfg=0$, feasibility forces $z=0$. If $\qcon=0$, every feasible point is
equally close; returning CFG selects one such point. \qed

\paragraph{Rotation and bounded deviation (Proposition~\ref{prop:rotation}).}
The output $\qtrcg=\rcfg\qcon/\norm{\qcon}$ has norm $\rcfg$ and makes angle
$\theta$ with $\qcfg$. Both vectors belong to $\range(Q)$, hence
$S(\vtrcg-\vcfg)=0$. The law of cosines gives
\begin{equation*}
  \norm{\vtrcg-\vcfg}^{2}
  =2\rcfg^{2}(1-\cos\theta)
  =4\rcfg^{2}\sin^2(\theta/2).
\end{equation*}
This proves Equation~\eqref{eq:chord}; the frame-shared components of
\trcg{} and CFG agree by construction. For
non-collinear vectors, the change is a planar rotation; the norm and chord
identities also hold in the collinear limits. \qed

\paragraph{Small-contrast limit (Corollary~\ref{cor:tangent}).}
For $f(z)=z/\norm{z}$,
\begin{equation*}
  Df_{\qcfg}[\xi]=\rcfg^{-1}
  \left(\Id-\frac{\qcfg\qcfg^{\!\top}}{\rcfg^{2}}\right)\xi.
\end{equation*}
If $\norm{\xi}\leq\gamma\rcfg$ with fixed $\gamma<1$, the segment from
$\qcfg$ to $\qcfg+\xi$ stays at least $(1-\gamma)\rcfg$ from zero. Its
second derivative is therefore bounded, giving
\begin{equation*}
  \rcfg f(\qcfg+\xi)=\qcfg+
  \left(\Id-\frac{\qcfg\qcfg^{\!\top}}{\rcfg^{2}}\right)\xi
  +O_\gamma\!\left(\frac{\norm{\xi}^{2}}{\rcfg}\right).
\end{equation*}
Substitute $\xi=\lambda g=\lambda c_\parallel\qcfg+\lambda g_\perp$.
The linear term is $\lambda g_\perp$, which proves
Equation~\eqref{eq:tangent}. \qed

\begin{proposition}[Effect of the contrast weight]
\label{prop:lambda}
Let $\rcfg>0$, $h=\norm{g_\perp}>0$ and $\lambda\geq0$. The angle between
$\qcfg$ and $\qcon(\lambda)=\qcfg+\lambda g$ increases strictly with
$\lambda$ and approaches a limit below $\pi$. Its deviation from CFG increases
but remains below $2\rcfg$.
\end{proposition}
\begin{proof}
In the orthonormal coordinates $(\qcfg/\rcfg,g_\perp/h)$, the proposal is
$(\rcfg(1+\lambda c_\parallel),\lambda h)$. Thus
\begin{equation*}
  \theta(\lambda)=\atantwo(\lambda h,\rcfg(1+\lambda c_\parallel)),
  \qquad
  \theta'(\lambda)=\frac{\rcfg h}{\norm{\qcon(\lambda)}^2}>0.
\end{equation*}
Its limit is $\atantwo(h,\rcfg c_\parallel)<\pi$; the chord formula gives
the deviation bound. If $h=0$, the proposal is collinear with CFG: a positive
coefficient returns CFG, a negative coefficient reverses its temporal
component, and a zero coefficient uses the CFG fallback.
\end{proof}

\paragraph{Local temporal error (Theorem~\ref{thm:risk}).}
Let $r_\star=\norm{\qstar}>0$, $\rho=\norm{\qcon}$ and
$r_\beta=r_\star\cos\beta$. The law of cosines gives
\begin{align*}
  \norm{\qtrcg-\qstar}^{2}-\norm{\qcfg-\qstar}^{2}
    &=2\rcfg r_\star(\cos\alpha-\cos\beta),\\
  \norm{\qtrcg-\qstar}^{2}-\norm{\qcon-\qstar}^{2}
    &=(\rcfg-r_\beta)^2-(\rho-r_\beta)^2.
\end{align*}
Cosine is decreasing on $[0,\pi]$, so these differences are non-positive
exactly under the conditions in
Equations~\eqref{eq:dominate-cfg}--\eqref{eq:dominate-pag}. Here $r_\beta$ is
a signed projection and may be negative. The optimal nonnegative radius along
the proposal direction is $\max(r_\beta,0)$; the comparison identities remain
valid with the signed $r_\beta$. \qed

\section{Properties, Scope and Design}
\label{app:further}
\label{app:scope}

The conserved norm belongs to the guidance increment $v-\vc$. The full
prediction also includes the conditional component $Q\vc$, so its temporal
norm can change. At a fixed state, the reverse triangle inequality and
Equation~\eqref{eq:chord} give
\begin{equation*}
  \left|\norm{Q\vtrcg}-\norm{Q\vcfg}\right|
  \leq\norm{\vtrcg-\vcfg}
  =2\rcfg\sin(\theta/2).
\end{equation*}
Sampling can then take the rules to different latent states. The sampler
bound below relates their local field difference to this trajectory error
under explicit Lipschitz assumptions. The constraint is defined before
decoding and does not fix pixel-space optical flow.

\subsection{The frame-axis constraints}
\label{app:canonical}

\begin{proposition}[Canonical temporal split]
\label{prop:canonical}
For $T\geq2$, the orthogonal projectors commuting with both frame permutations
and a common orthogonal change of channel--space basis are $0,S,Q,\Id$.
\end{proposition}
\begin{proof}
Identify $\Vspace=\R^{\dS}\otimes\R^T$. Commuting with every common
orthogonal feature transform restricts an operator to $\Id\otimes B$:
each frame-to-frame block must commute with sign flips and feature-coordinate
permutations, hence must be a scalar identity.
Commuting with all frame permutations makes the diagonal entries of $B$ equal
and its off-diagonal entries equal. Hence $\Id\otimes B=\alpha S+\beta Q$.
Idempotence forces $\alpha,\beta\in\{0,1\}$.
\end{proof}
The result concerns the chosen coordinate symmetries. It does not constrain
the model's use of temporal order or spatial locality.

\begin{proposition}[Feasible corrections form an orbit]
\label{prop:orbit}
Let $\Hgroup$ fix $\range(S)$ pointwise and act orthogonally on $\range(Q)$.
Then
\begin{equation}
  e'\in\Hgroup\cdot e
  \iff Se'=Se\ \text{and}\ \norm{Qe'}=\norm{Qe}.
  \label{eq:orbit}
\end{equation}
Consequently $\Mset(\ecfg)=\Hgroup\cdot\ecfg$, and
$(Se,\norm{Qe})$ separates these orbits.
\end{proposition}
\begin{proof}
The forward implication follows from orthogonality. Conversely, write the
common temporal norm as $\ell$. If $\ell=0$, then $e'=e$. If $\ell>0$, an
orthogonal map of $\range(Q)$ sends $Qe$ to $Qe'$; extend it by the identity
on $\range(S)$ to obtain a member of $\Hgroup$.
\end{proof}
Thus \trcg{} selects the closest correction to the additive proposal at
CFG's shared component and frame-varying norm.

\subsection{Limits and stability of the operator}
\label{app:operator}

\begin{proposition}[Operator identities]
\label{prop:operator}
Let $\Tipagop(\ecfg,\econ)$ denote the exact projection with CFG chosen when
$\qcon=0$.
\begin{enumerate}
  \item[(i)] It is idempotent:
  $\Tipagop(\ecfg,\Tipagop(\ecfg,\econ))=\Tipagop(\ecfg,\econ)$.
  \item[(ii)] It returns CFG when $\lambda=0$, $\vw=\vc$, $w=1$, $T=1$,
  or $\qcon$ is a positive multiple of $\qcfg$.
  \item[(iii)] For $\omega>0$,
  $\Tipagop(\omega\ecfg,\omega\econ)=\omega\Tipagop(\ecfg,\econ)$.
  \item[(iv)] For $G\in\Hgroup$,
  $\Tipagop(G\ecfg,G\econ)=G\Tipagop(\ecfg,\econ)$.
  \item[(v)] At fixed $\ecfg$, proposals with temporal norm at least $b>0$
  give a Lipschitz constant $2\rcfg/b$.
\end{enumerate}
\end{proposition}
\begin{proof}
For (i), the first output is feasible and is its own closest feasible point.
For (ii), the zero-contrast cases give $\econ=\ecfg$; $w=1$ or $T=1$ gives
$\rcfg=0$; normalising a positive multiple of $\qcfg$ recovers $\qcfg$.
For (iii)--(iv), use linearity of $S,Q$ and invariance of the norm under
orthogonal maps. For (v),
\begin{equation*}
  \left\|\frac{u}{\norm{u}}-\frac{v}{\norm{v}}\right\|
  \leq\frac{2\norm{u-v}}{\max(\norm{u},\norm{v})}
  \leq\frac{2\norm{u-v}}{b}.
\end{equation*}
Multiply by $\rcfg$.
\end{proof}
These identities hold for the analytic rule. The numerical guard handles
near-zero frame-varying components, and the final dtype conversion introduces
roundoff.

\subsection{Random directions in the frame-varying subspace}
\label{app:random}

\begin{proposition}[Random-angle concentration]
\label{prop:concentration}
Fix $\qcfg\neq0$ and let $u$ be uniform on the unit sphere of
$\range(Q)$, of dimension $n=\dQ\geq1$. For
$C=\inner{\qcfg/\rcfg}{u}$,
\begin{equation*}
  \E C=0,\qquad \E C^2=1/n,\qquad
  \Prob(|C|\geq t)\leq2\exp(-nt^2/2),\quad 0\leq t\leq1.
\end{equation*}
\end{proposition}
\begin{proof}
Rotational symmetry gives the moments of a sphere coordinate for $k\geq1$:
$\E C^{2k}=(2k-1)!!/[n(n+2)\cdots(n+2k-2)]$ and odd moments are zero.
Bounding the denominator by $n^k$ yields
$\E e^{sC}\leq e^{s^2/(2n)}$. Chernoff's bound with $s=nt$ gives each tail.
\end{proof}
For the Wan latent shape $\LatentChannels\times\LatentFrames\times
\LatentHeight\times\LatentWidth$, $n=\InnovationDim$ and the cosine standard
deviation is approximately $\RandomCosScaleVal$. Moreover,
$\E\norm{\rcfg u-\qcfg}^2=2\rcfg^2$: a typical random direction moves about
$\sqrt2\rcfg$, or 71\% of the maximum allowed deviation. A future experiment could test the contribution of the contrast-derived
direction by replacing it with a random direction while preserving both
CFG constraints.

\subsection{Propagation through a sampler}
\label{app:sampler}

\begin{proposition}[Coupled-sampler bound]
\label{prop:sampler}
Let a deterministic update $x_{k-1}=F_k(x_k,v_k)$ be $\eta_k$-Lipschitz in
the field argument, and let its CFG step map be $L_k$-Lipschitz in the state.
If the fields differ by at most $\epsilon_k$ on the visited states, two runs
with identical initial state satisfy
\begin{equation}
  \norm{x_0^{\trcg}-x_0^{\cfg}}
  \leq\sum_{k=1}^K\eta_k\epsilon_k\prod_{j=1}^{k-1}L_j.
  \label{eq:sampler-bound}
\end{equation}
\end{proposition}
\begin{proof}
Adding and subtracting the CFG update at the \trcg{} state gives
$\Delta_{k-1}\leq\eta_k\epsilon_k+L_k\Delta_k$. Unroll this recurrence
from $\Delta_K=0$.
\end{proof}
For a multistep solver, $x_k$ denotes the augmented state including its
history; projection gives the same bound for its latent component.
Equation~\eqref{eq:chord} supplies
$\epsilon_k\leq2\sup_x\norm{Q\ecfg^{(k)}(x)}$, and the local field difference
is zero outside the contrast window. The Lipschitz constants are not estimated
in the experiments. The bound concerns latent-state error rather than
perceptual quality.

\subsection{Design choices}
\label{app:faq}

\paragraph{Reference and scale.}
Anchoring at the conditional prediction makes $e=v-\vc$ the extra guidance
correction and makes $w=1$ its zero reference. Anchoring at CFG would instead
give CFG a zero frame-varying magnitude. A scalar CFG rescaling cannot introduce a non-collinear
temporal direction; lowering $\lambda$ scales all additive contrast terms,
while \trcg{} removes the shared shift and radial change to first order
(Corollary~\ref{cor:tangent}). A global prediction rescaling does not generally
enforce both frame-axis constraints.

\paragraph{Magnitude granularity.}
One norm per sample allows frame-varying guidance to be redistributed
across channels and locations. Per-location or per-frequency norms would
restrict that redistribution further. We have not evaluated these stronger
constraints.

\section{Implementation and Evaluation Details}
\label{app:implementation}

\subsection{Tensor layout and numerical guard}
PAG and \trcg{} use the same perturbed prediction. On Wan, the Diffusers
processor replaces attention with the identity~\citep{vonplaten2022diffusers,ahn2024pag}.
The larger backbones use equivalent hooks on the layers listed in
Table~\ref{tab:protocol}. \trcg{} combines the conditional, unconditional
and perturbed predictions after these model evaluations.

Wan and HunyuanVideo store predictions as $[B,C,T,H,W]$, so the frame axis
is 2. CogVideoX uses $[B,T,C,H,W]$, with frame axis 1. Both indices are
zero-based. Temporal means and norms are computed in float32. Each norm
reduces all non-batch axes to give one radius per video. The final prediction
is cast back to the model dtype.

\noindent\begin{minipage}{\linewidth}
The pseudocode below takes the precomputed predictions in float32:
{\small
\begin{verbatim}
e_cfg = cfg - cond
e_add = additive - cond
shared = frame_mean(e_cfg, frame_axis, broadcast=True)
q_cfg = e_cfg - shared
q_add = e_add - frame_mean(e_add, frame_axis, broadcast=True)
r = sample_l2(q_cfg)       # reduce all non-batch axes
rho = sample_l2(q_add)
threshold = eps * max(r, 1)
candidate = cond + shared + (r / max(rho, threshold)) * q_add
return where(rho > threshold, candidate, cfg)
\end{verbatim}
}
\end{minipage}

The operations \texttt{max} and \texttt{where} act separately on each video;
$\varepsilon=\StabilityEpsVal$. The guard returns CFG when the proposal's
frame-varying norm is at or below the threshold, avoiding division by a
near-zero norm. This includes the single-frame case. In exact arithmetic,
CFG satisfies the constraints, but the guarded output need not be the
closest point to a nonzero proposal. Casting back to the model dtype
introduces roundoff in the identities of Appendix~\ref{app:operator}.

\subsection{Compute and timing}
The projection adds tensor reductions and rescaling, with the same denoiser
cost as PAG. Table~\ref{tab:cost} counts denoiser evaluations, while
Table~\ref{tab:runtime} measures generation time. Wan and CogVideoX methods
ran sequentially in the same processes. HunyuanVideo timings come from
separate jobs on the same GPU type. We compare times within each backbone,
since hardware and output sizes differ across backbones.

\begin{table}[ht]
  \centering
  \caption{Denoiser evaluations per generated video. CFG, TCFG and
  CFG-Zero$^\star$ use two evaluations per step. PAG and \trcgname{} add a
  weakened-model evaluation only in \PagWindow{}; their listed totals are
  schedule-dependent upper bounds. STG-A uses three evaluations per step.}
  \label{tab:cost}
  \small
  \begin{tabular}{lrrrr}
    \toprule
    Backbone & Steps & CFG / TCFG / CFG-Zero$^\star$ & PAG / \trcgtable{} & STG-A \\
    \midrule
    \BackboneA{} & \StepsA{} & \BranchA{} & \BranchMaxA{} & 90 \\
    \BackboneB{} & \StepsB{} & \BranchB{} & \BranchMaxB{} & 150 \\
    \BackboneC{} & \StepsC{} & \BranchC{} & \BranchMaxC{} & 150 \\
    \bottomrule
  \end{tabular}
\end{table}

\begin{table}[ht]
  \centering
  \caption{Mean generation time per video. Timing includes denoising,
  decoding, validation and MP4 export, and excludes loading, queueing and
  scoring. Wan and CogVideoX use 978 and 326 records per method on A100 GPUs.
  HunyuanVideo uses 60 records per method from separate H100 jobs.}
  \label{tab:runtime}
  \small
  \begin{tabular}{lrrr}
    \toprule
    Method & \BackboneA{} (s) & \BackboneB{} (min) & \BackboneC{} (min) \\
    \midrule
    CFG                & 37.71 & 21.80 & 17.01 \\
    PAG                & 40.44 & 23.67 & 18.40 \\
    TCFG               & 37.78 & 21.81 & 17.03 \\
    CFG-Zero$^\star$   & 37.72 & 21.49 & 17.02 \\
    STG-A              & 54.70 & 31.98 & 25.11 \\
    \trcgtable{}           & 40.48 & 23.66 & 18.41 \\
    \bottomrule
  \end{tabular}
\end{table}

\subsection{Sampling configuration and baselines}
\label{app:protocol}

\begin{table}[ht]
  \centering
  \caption{Sampling configuration for Tables~\ref{tab:quality}
  and~\ref{tab:vbench}. Within each backbone, methods share the sampler,
  output size, step count and negative prompt. Guidance settings specific
  to each method are listed separately.}
  \label{tab:protocol}
  \small
  \begin{tabular}{llll}
    \toprule
    Item & \BackboneA{} & \BackboneB{} & \BackboneC{} \\
    \midrule
    Parameters                & \ParamsA{} & \ParamsB{} & \ParamsC{} \\
    Resolution                & \ResA{} & \ResB{} & \ResC{} \\
    Frames / FPS              & \FramesA{} / \FpsA{} & \FramesB{} / \FpsB{} & \FramesC{} / \FpsC{} \\
    Sampler                   & flow matching, UniPC & flow matching, Euler & DDIM \\
    Steps                     & \StepsA{} & \StepsB{} & \StepsC{} \\
    CFG scale                 & \CfgScaleA{} & \CfgScaleB{} & \CfgScaleC{} \\
    Negative prompt           & model default & empty & empty \\
    TCFG nominal scale        & \TcfgScale{} & \TcfgScale{} & \TcfgScale{} \\
    CFG-Zero$^\star$ zeroed steps & 1 & 1 & 1 \\
    STG-A block / scale / rescale & 22 / 1.0 / 0.7 & 39 / 1.0 / 0.7 & 31 / 1.0 / 0.7 \\
    Contrast weight          & \PagScale{} & \PagScale{} & \PagScale{} \\
    Weakened layers          & \LayersA{} & \LayersB{} & \LayersC{} \\
    Contrast window          & \PagWindow{} & \PagWindow{} & \PagWindow{} \\
    Transformer precision     & bfloat16 & bfloat16 & bfloat16 \\
    Seeds                     & \HoldoutSeeds{} & 104729 & 104729 \\
    Videos                    & 5{,}868 & 1{,}956 & 1{,}956 \\
    \midrule
    \multicolumn{4}{l}{\emph{Shared across backbones}}\\
    Prompts                   & \multicolumn{3}{l}{326, every VBench prompt assigned to a quality dimension} \\
    Prompt manifest SHA-256   & \multicolumn{3}{l}{\ManifestHash} \\
    Development seeds         & \multicolumn{3}{l}{\DevSeeds{} (\BackboneA{} only)} \\
    \bottomrule
  \end{tabular}
\end{table}

All backbones use the same \NumPrompts{} evaluation prompts, with three
seeds on Wan and one on each larger model. VBench uses its official subsets.
Subject consistency, motion smoothness and dynamic degree each use 72 prompts.
Background consistency uses 86, and temporal flickering uses 75. Aesthetic
quality and overall consistency each use 93. VideoScore, VQAScore and CLIP
use all \NumPrompts{} prompts.

Development and evaluation seeds are disjoint. Four evaluation prompts also
appear in the development panel. Guidance settings were fixed before the
evaluation videos were generated. We transferred the weakened layers across
models by relative depth.

The main evaluation includes completed generations produced with the
configurations in Table~\ref{tab:protocol}. We use generation records to
verify that methods share the same initial latent for each backbone,
prompt, and seed, and to verify each video's SHA-256 checksum. Each
evaluated video contributes exactly one finite score per applicable metric.

\paragraph{TCFG.}
TCFG uses nominal scale \TcfgScale{} on every backbone. Its scale is not
directly comparable to CFG's because the update formulas differ. If the
conditional and unconditional predictions have equal norms and a positive
inner product, the leading joint singular direction is $\vc+\vu$.
Projecting $\vu$ onto it gives $(\vc+\vu)/2$. In this case, nominal scale
$w$ corresponds to CFG scale $(w+1)/2$. Under this approximation, the fixed
setting matches Wan's CFG scale 3 but is weaker than scale 6 on the larger
models. TCFG was not retuned.

\paragraph{CFG-Zero$^\star$ and STG-A.}
CFG-Zero$^\star$ sets the velocity used by the first solver step to zero.
From the second step, it rescales the unconditional prediction and applies CFG:
\begin{align*}
  s^\star&=\frac{\inner{\vc}{\vu}}{\norm{\vu}^2+10^{-8}},\\
  v_{\rm Zero}&=s^\star\vu+w(\vc-s^\star\vu),
\end{align*}
The update uses no additional guidance rescaling.

STG-A skips one attention sublayer and retains its feed-forward sublayer.
It forms $v_{\rm raw}=\vu+w(\vc-\vu)+(\vc-v_{\rm skip})$, then applies
the following variance rescaling to the full prediction:
\begin{equation*}
  \left(0.7\frac{\operatorname{std}(\vc)}
  {\operatorname{std}(v_{\rm raw})}+0.3\right)v_{\rm raw}.
\end{equation*}
The published relative depth 35/48 maps to blocks 22/30, 39/54 and 31/42.
Only the attention-skip variant with rescaling is included in the evaluation.

\paragraph{Aggregation.}
For method $A$ and metric $m$,
\begin{equation*}
  \overline m(A)=\frac1{|\mathcal P_m|}
  \sum_{p\in\mathcal P_m}\frac1K\sum_{k=1}^K m(A,p,\sigma_k),
\end{equation*}
We first average scores over seeds for each prompt, then average over the
prompt subset $\mathcal P_m$ for metric $m$. Here $\sigma_k$ is the initial
noise for seed $k$, and $K$ is three on Wan and one on each larger backbone.
Methods use the same prompts and seeds. The five VideoScore axes, VQAScore,
CLIP and seven VBench dimensions give 14 metrics. VS-5 averages the five
VideoScore axes, so it is excluded from this count.

\section{Supplementary Results}
\label{app:complete-results}

Table~\ref{tab:rank-family} summarises the main scores across four metric
families. Each metric ranks the six methods within a backbone. We average
ranks within VideoScore, VQAScore, CLIP and VBench, then give the four
families equal weight.

\begin{table}[ht]
  \centering
  \caption{Family-balanced average rank of the six methods, computed from
  Tables~\ref{tab:quality} and~\ref{tab:vbench}. The four metric families
  receive equal weight, and VS-5 is excluded. Lower is better; rank 1 is best
  and tied methods share their average rank.}
  \label{tab:rank-family}
  \small
  \begin{tabular}{lccc}
    \toprule
    Method & \BackboneA{} & \BackboneB{} & \BackboneC{} \\
    \midrule
    CFG & \FRcfgA & \FRcfgB & \FRcfgC \\
    PAG & \FRpagA & \FRpagB & \FRpagC \\
    TCFG & \underline{\FRtcfgA} & \FRtcfgB & \FRtcfgC \\
    CFG-Zero$^\star$ & \FRczA & \underline{\FRczB} & \FRczC \\
    STG-A & \FRstgA & \FRstgB & \textbf{\FRstgC} \\
    \trcgtable{} & \textbf{\FRtipagA} & \textbf{\FRtipagB} & \underline{\FRtipagC} \\
    \bottomrule
  \end{tabular}
\end{table}

\subsection{Motion diagnostics and constraint ablation}
Table~\ref{tab:diagnostics} reports visual consistency and motion measured
on a supplementary set of decoded videos. The rankings in
Table~\ref{tab:rank-family} use only the main evaluation metrics. Because
\trcg{} constrains the latent guidance increment, its motion after decoding
can differ from CFG's.

\begin{table}[ht]
  \centering
  \caption{Decoded-video consistency and motion on the supplementary video
set. We report DINOv2 similarity between consecutive sampled frames and
between the first and last frames. Higher similarity indicates greater
consistency. The flow-warp residual measures alignment error after
optical-flow warping, with lower values indicating better alignment.
Farneb\"ack flow magnitude measures the amount of motion.}
  \label{tab:diagnostics}
  \small
  \resizebox{\textwidth}{!}{%
  \begin{tabular}{llrrrr}
    \toprule
    Backbone & Method & DINOv2 adjacent & DINOv2 first--last
             & Flow-warp residual & Farneb\"ack magnitude \\
    \midrule
    \BackboneA{} & CFG     & 0.9628 & 0.8254 & 0.0151 & 2.270 \\
                 & PAG     & 0.9831 & 0.9193 & 0.0199 & 1.653 \\
                 & TCFG    & 0.9629 & 0.8245 & 0.0151 & 2.274 \\
                 & CFG-Zero$^\star$ & 0.9544 & 0.7945 & 0.0172 & 2.442 \\
                 & STG-A   & 0.9597 & 0.8216 & 0.0196 & 2.864 \\
                 & \trcgtable{} & 0.9674 & 0.8611 & 0.0135 & 2.207 \\
    \addlinespace
    \BackboneB{} & CFG    & 0.9588 & 0.7528 & 0.0364 & 5.631 \\
                 & PAG    & 0.9550 & 0.7556 & 0.0445 & 5.899 \\
                 & TCFG   & 0.9585 & 0.7498 & 0.0379 & 5.350 \\
                 & CFG-Zero$^\star$ & 0.9597 & 0.7591 & 0.0385 & 6.533 \\
                 & STG-A  & 0.9470 & 0.7069 & 0.0534 & 7.760 \\
                 & \trcgtable{} & 0.9573 & 0.7721 & 0.0393 & 5.812 \\
    \addlinespace
    \BackboneC{} & CFG     & 0.9762 & 0.8871 & 0.0230 & 2.521 \\
                 & PAG     & 0.9692 & 0.8891 & 0.0384 & 2.537 \\
                 & TCFG    & 0.9709 & 0.8645 & 0.0280 & 2.810 \\
                 & CFG-Zero$^\star$ & 0.9914 & 0.9081 & 0.0241 & 0.381 \\
                 & STG-A   & 0.9802 & 0.8960 & 0.0235 & 1.651 \\
                 & \trcgtable{} & 0.9791 & 0.9028 & 0.0223 & 2.610 \\
    \bottomrule
  \end{tabular}}
\end{table}

Table~\ref{tab:ablation} compares \trcg{} with two variants that each retain
one of its constraints. \mocg{} adds frame-shared contrast after removing
the component parallel to CFG's frame-shared correction. \iocg{} adds the
component of the frame-varying contrast orthogonal to CFG's frame-varying
correction. The main evaluation uses the full two-constraint rule.

\begin{table}[ht]
  \centering
  \caption{Constraint ablation on \DevPrompts{} Wan~2.1 development prompts
  with seeds \DevSeeds{}. Let $e=v-\vc$ denote the guidance increment. The
  constraint columns indicate whether each variant preserves CFG's
  frame-shared component $Se$ and frame-varying magnitude $\norm{Qe}$.
  The ``Proposal direction'' column describes how each variant uses the
  direction of the additive proposal. Higher scores are better for all
  seven metrics.}
  \label{tab:ablation}
  \small
  \resizebox{\textwidth}{!}{%
  \begin{tabular}{lcccrrrrrrr}
    \toprule
    Variant & Keeps $Se$ & Keeps $\norm{Qe}$ & Proposal direction & VS visual
      & VS temporal & VS dynamic & VS align.\ & VS factual & VQAScore
      & VB subject \\
    \midrule
    CFG      & \multicolumn{3}{c}{reference} & 3.3758 & 3.2042 & 3.4987 & 3.2401 & 3.1842 & 0.6188 & 0.9597 \\
    \mocg{} & \xmark & \cmark & \xmark & 3.1828 & 3.0319 & 3.2138 & 3.0634 & 2.9645 & 0.6376 & 0.9668 \\
    \iocg{} & \cmark & \xmark & partly & 3.2747 & 3.1221 & 3.3540 & 3.1639 & 3.0695 & 0.6455 & 0.9768 \\
    \trcgtable{} & \cmark & \cmark & \cmark & 3.4031 & 3.2453 & 3.4992 & 3.2723 & 3.2180 & 0.6296 & 0.9709 \\
    \bottomrule
  \end{tabular}}
\end{table}

\FloatBarrier
\section{Metric Diagnostics}
\label{app:audit}

\subsection{Correlated VideoScore axes}
We compute Pearson correlations among the five VideoScore axes on
\AuditClips{} Wan~2.1 control clips. For each of 20 prompts, we use three
noise draws with both CFG at scale 3 and TCFG at nominal scale 5. The
control prompts are disjoint from the main evaluation prompts.

\begin{table}[ht]
  \centering
  \caption{Pearson correlations among the five VideoScore axes on
  \AuditClips{} Wan~2.1 control clips. The matrix eigenvalues
  are 4.540, 0.367, 0.070, 0.014 and 0.009. The leading eigenvector has
  near-equal loadings: 0.464, 0.448, 0.423, 0.444 and 0.455.}
  \label{tab:vs-corr}
  \small
  \begin{tabular}{lccccc}
    \toprule
     & visual & temporal & dynamic & alignment & factual \\
    \midrule
    visual quality          & 1.000 & 0.973 & 0.850 & 0.903 & 0.980 \\
    temporal consistency    & 0.973 & 1.000 & 0.747 & 0.833 & 0.988 \\
    dynamic degree          & 0.850 & 0.747 & 1.000 & 0.920 & 0.789 \\
    text-to-video alignment & 0.903 & 0.833 & 0.920 & 1.000 & 0.858 \\
    factual consistency     & 0.980 & 0.988 & 0.789 & 0.858 & 1.000 \\
    \bottomrule
  \end{tabular}
\end{table}

The leading eigenvalue accounts for \VSVarExplained\% of VideoScore variance,
with similar loadings across the five axes (Table~\ref{tab:vs-corr}). The axes
therefore tend to vary together in this control set. This motivates giving
metric families equal weight in Table~\ref{tab:rank-family}.

\FloatBarrier
\section{Additional Visual Examples}
\label{app:qualitative}

The qualitative comparisons illustrate motion, subject consistency, and
prompt adherence on Wan~2.1 and HunyuanVideo~1.5. Within each panel, methods
share the prompt, seed, and initial latent. The Wan~2.1 panels show
frames 0, 6, 13, 19, 26, and 32. Green boxes highlight preserved visual
details, and dashed red boxes indicate visible errors in the displayed frames.

\begin{figure}[h!]
  \centering
  \appexample{\includegraphics[width=0.86\textwidth]{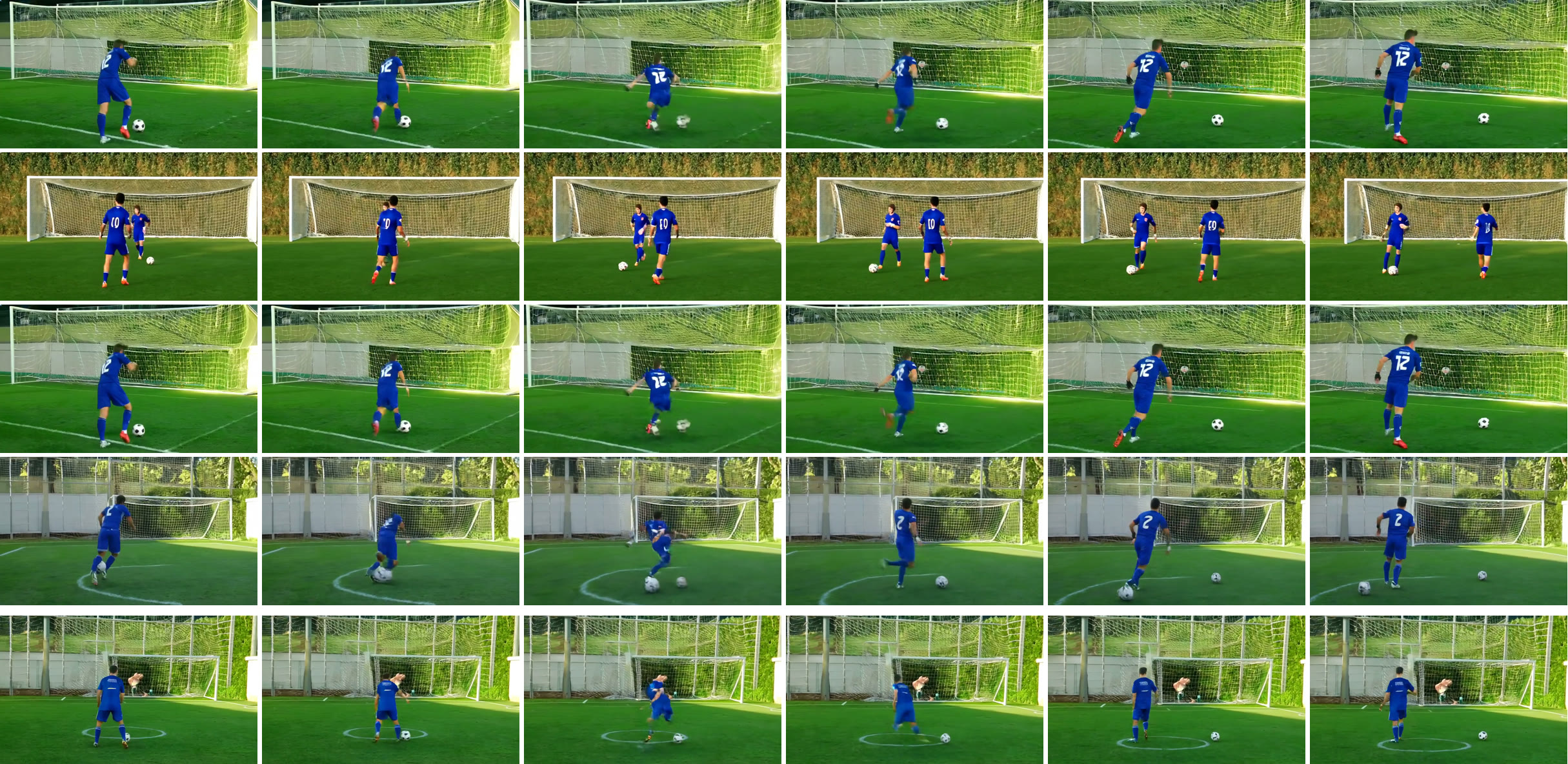}}{Goalkeeper}{\fiverulelabels}{5}{
    \gbox[hlbad]{0}{4}{0.50}{0.25}{0.96}{0.58}
    \gbox[hlbad]{1}{3}{0.30}{0.28}{0.70}{0.92}
    \gbox{4}{3}{0.47}{0.26}{0.66}{0.62}
    \gbox{4}{4}{0.40}{0.26}{0.64}{0.62}}
  \caption{Wan~2.1. \emph{``A soccer player in a red jersey kicks the ball into the net, the
  goalkeeper diving, wide shot''} (seed 271828). Baselines omit the goalkeeper
  or duplicate the player; \trcg{} \textbf{\textit{is the only method to show a diving goalkeeper}}.
  No method renders the red jersey.}
  \label{fig:app-soccer}
\end{figure}

\begin{figure}[!tbp]
  \centering
  \appexample{\includegraphics[width=0.86\textwidth]{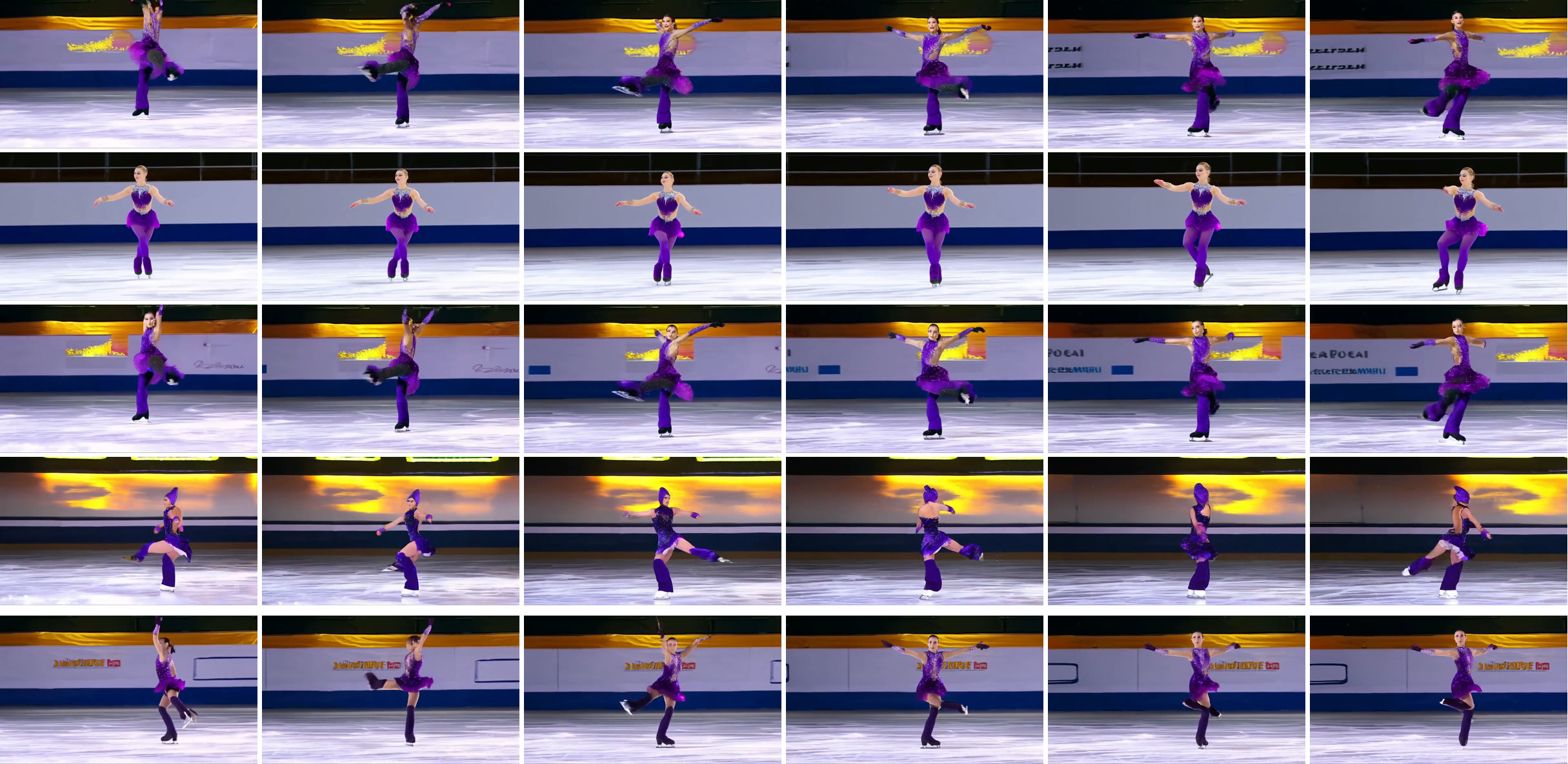}}{(a) Figure skater}{\fiverulelabels}{5}{
    \gbox[hlbad]{0}{3}{0.52}{0.40}{0.74}{0.70}
    \gbox[hlbad]{2}{4}{0.47}{0.42}{0.72}{0.95}
    \gbox[hlbad]{3}{2}{0.45}{0.06}{0.65}{0.38}
    \gbox{4}{3}{0.52}{0.40}{0.74}{0.70}
    \gbox{4}{4}{0.47}{0.42}{0.72}{0.95}}\\[10pt]
  \appexample{\includegraphics[width=0.86\textwidth]{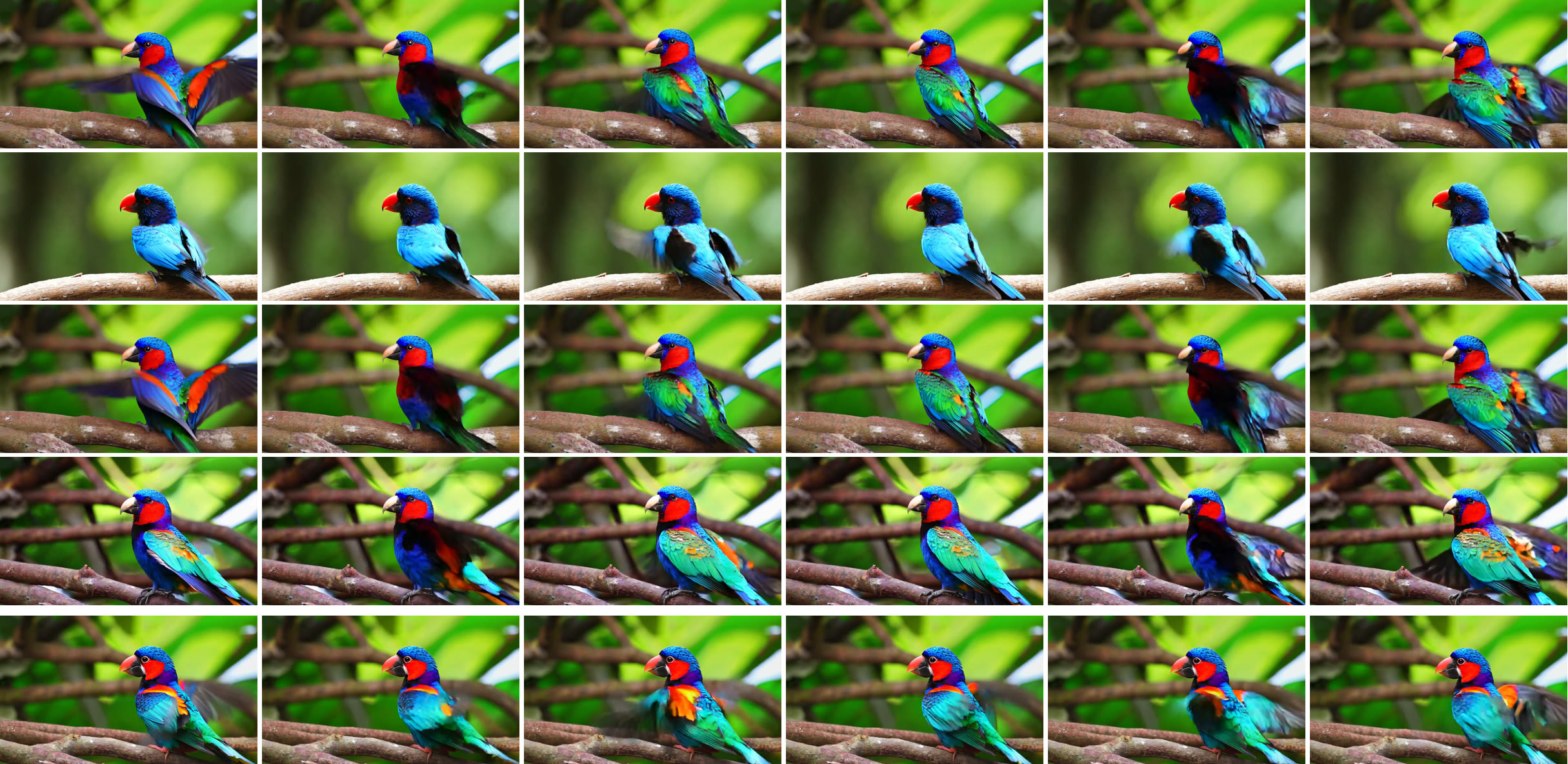}}{(b) Rainbow lorikeet}{\fiverulelabels}{5}{
      \gbox[hlbad]{0}{1}{0.435}{0.170}{0.945}{0.995}
      \gbox[hlbad]{0}{4}{0.480}{0.180}{0.990}{0.985}
      \gbox[hlbad]{1}{1}{0.440}{0.180}{0.965}{0.995}
      \gbox[hlbad]{2}{1}{0.435}{0.170}{0.945}{0.995}
      \gbox[hlbad]{2}{4}{0.470}{0.170}{0.995}{0.995}
      \gbox[hlbad]{3}{1}{0.440}{0.170}{0.995}{0.995}
      \gbox[hlbad]{3}{4}{0.475}{0.170}{0.995}{0.995}
      \gbox{4}{1}{0.435}{0.160}{0.965}{0.995}
      \gbox{4}{4}{0.455}{0.160}{0.995}{0.995}}
  \caption{Wan~2.1. Expanded method comparison for the figure-skater and
  lorikeet examples in Figure~\ref{fig:teaser}. \textbf{(a)}~CFG and TCFG
  distort the skater's legs. CFG-Zero$^\star$ adds a hood, and PAG produces
  little motion; \trcg{} \textbf{\textit{maintains a clear one-leg spin}}. \textbf{(b)}~\emph{``A blue-headed rainbow lorikeet with an orange-red beak flutters its green wings on a branch, flashing bright orange feathers''} (seed
  161803). Baselines render a red chest or an all-blue bird. CFG, TCFG and
  CFG-Zero$^\star$ also render the body dark in some frames; \trcg{}
  \textbf{\textit{keeps the orange chest and colors in every frame}}.}
  \label{fig:app-skater}
\end{figure}

\begin{figure}[!tbp]
  \centering
  \appexample{\includegraphics[width=0.86\textwidth]{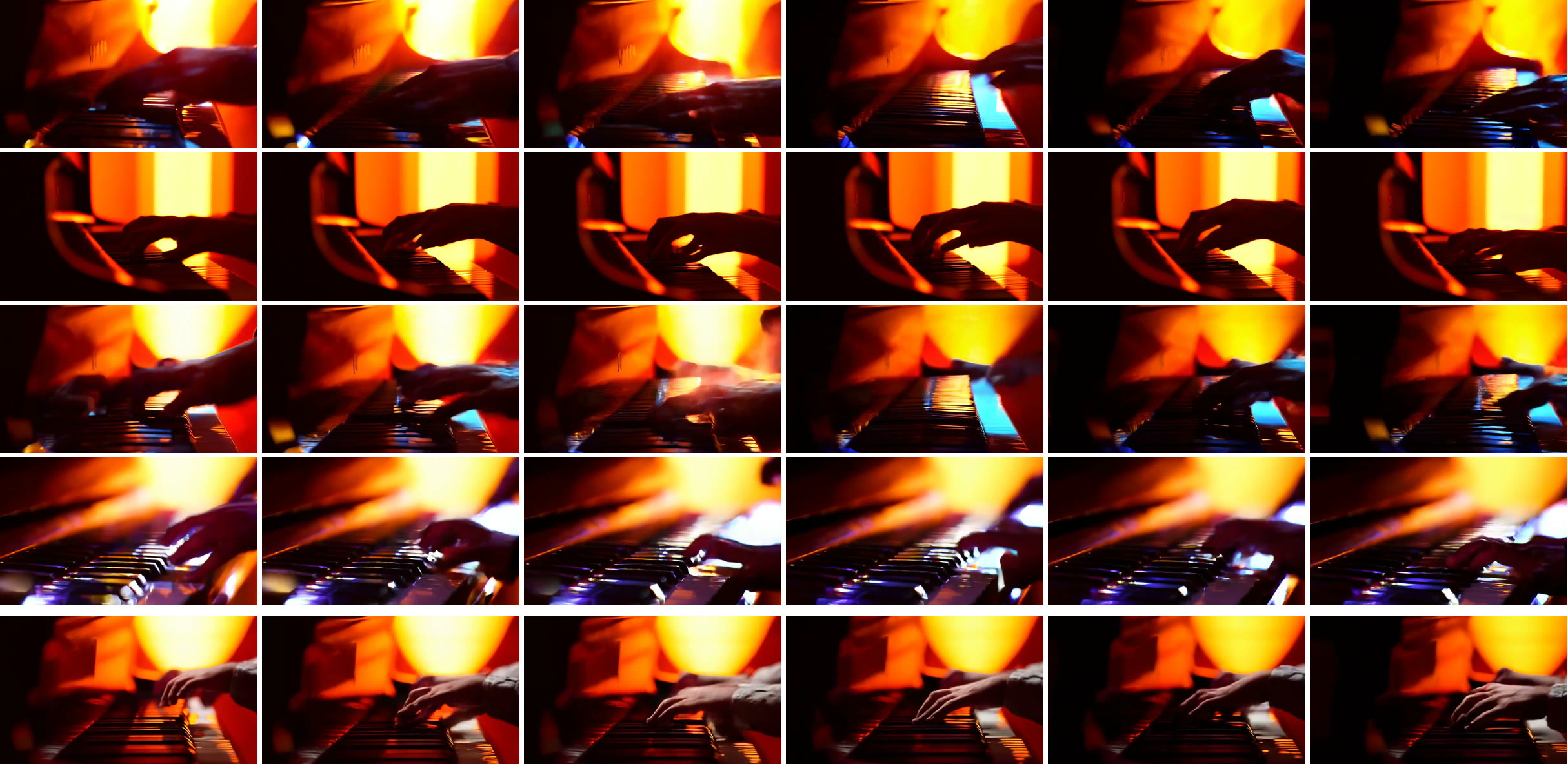}}{(a) Piano hands}{\fiverulelabels}{5}{
    \gbox[hlbad]{0}{3}{0.40}{0.22}{0.99}{0.95}
    \gbox[hlbad]{1}{3}{0.40}{0.22}{0.99}{0.95}
    \gbox[hlbad]{3}{3}{0.40}{0.22}{0.99}{0.95}
    \gbox{4}{3}{0.40}{0.22}{0.99}{0.95}}\\[10pt]
  \appexample{\includegraphics[width=0.86\textwidth]{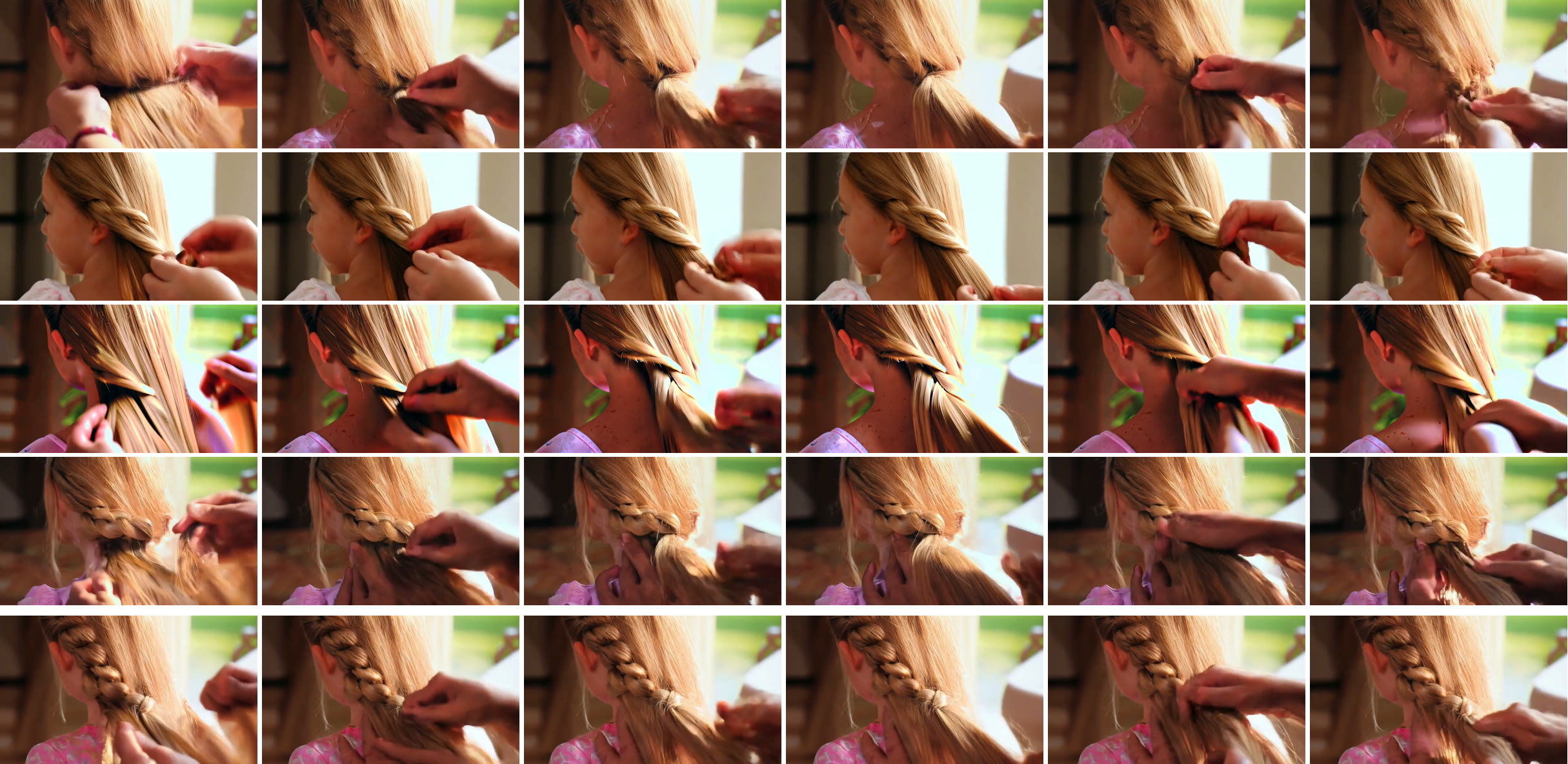}}{(b) Hair braiding}{\fiverulelabels}{5}{
    \gbox[hlbad]{0}{3}{0.42}{0.20}{0.88}{0.99}
    \gbox[hlbad]{1}{3}{0.33}{0.08}{0.76}{0.78}
    \gbox[hlbad]{3}{3}{0.42}{0.45}{0.88}{0.99}
    \gbox{4}{3}{0.12}{0.02}{0.74}{0.92}}
  \caption{Wan~2.1. \textbf{(a)}~\emph{``Close-up of two hands playing fast chords on a
  grand piano, fingers pressing black and white keys, warm stage light''} (seed
  161803). Baselines blur or darken the hand; \trcg{}
  \textbf{\textit{keeps a sharp hand with separate fingers}}. \textbf{(b)}~\emph{``Close-up of
  hands braiding a girl's long blonde hair into a single braid''} (seed 161803).
  Baselines produce a ponytail, a twist or loose hair strands; \trcg{}
  \textbf{\textit{keeps a woven braid}}.}
  \label{fig:app-piano}
\end{figure}

\begin{figure}[!tbp]
  \centering
  \appexample{\includegraphics[width=0.86\textwidth]{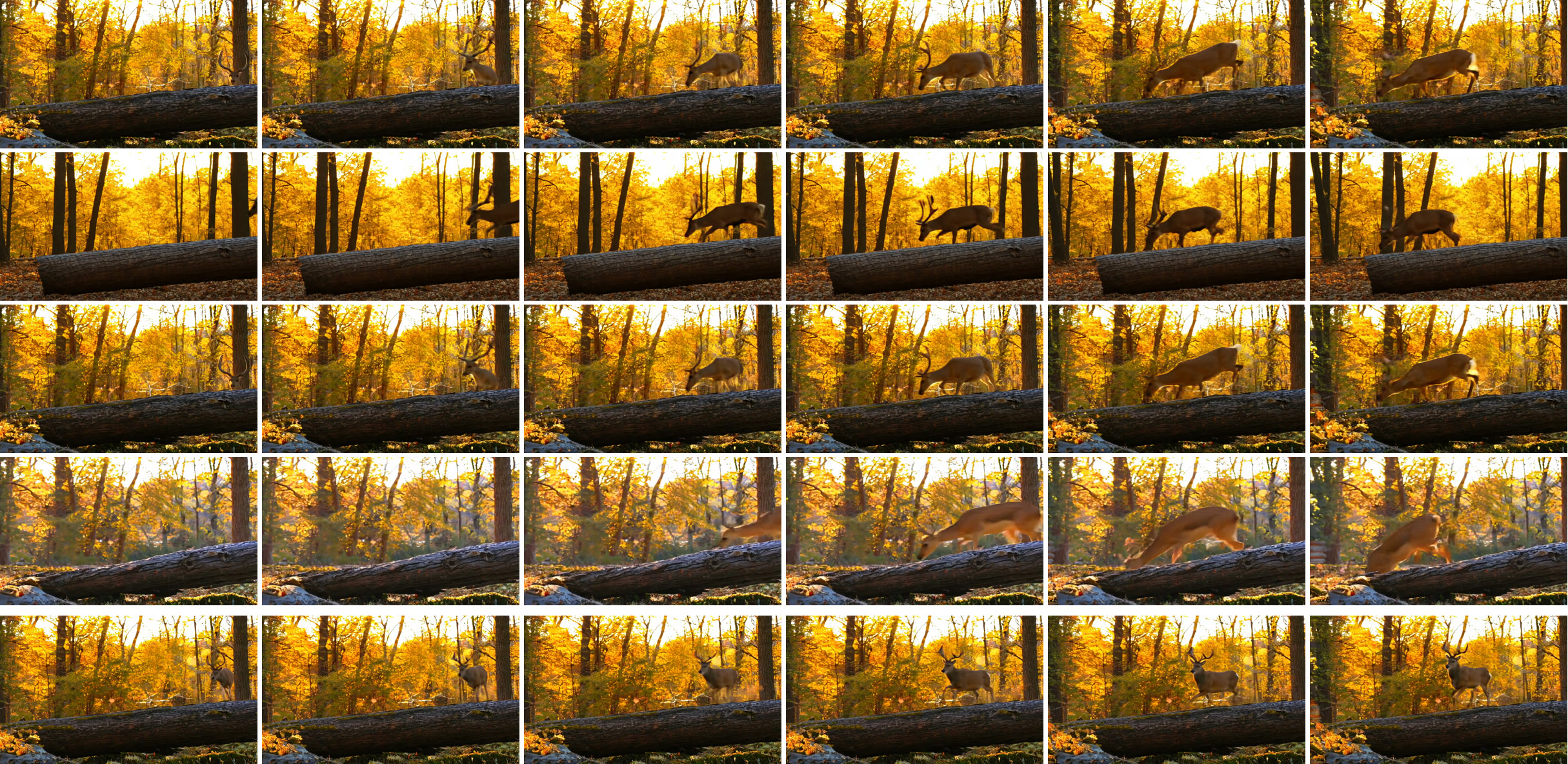}}{(a) Antlers}{\fiverulelabels}{5}{
    \gbox[hlbad]{0}{4}{0.30}{0.18}{0.82}{0.72}
    \gbox[hlbad]{1}{5}{0.20}{0.30}{0.66}{0.80}
    \gbox[hlbad]{3}{4}{0.24}{0.25}{0.82}{0.92}
    \gbox{4}{4}{0.46}{0.10}{0.80}{0.66}
    \gbox{4}{5}{0.44}{0.10}{0.78}{0.66}}\\[10pt]
  \appexample{\includegraphics[width=0.86\textwidth]{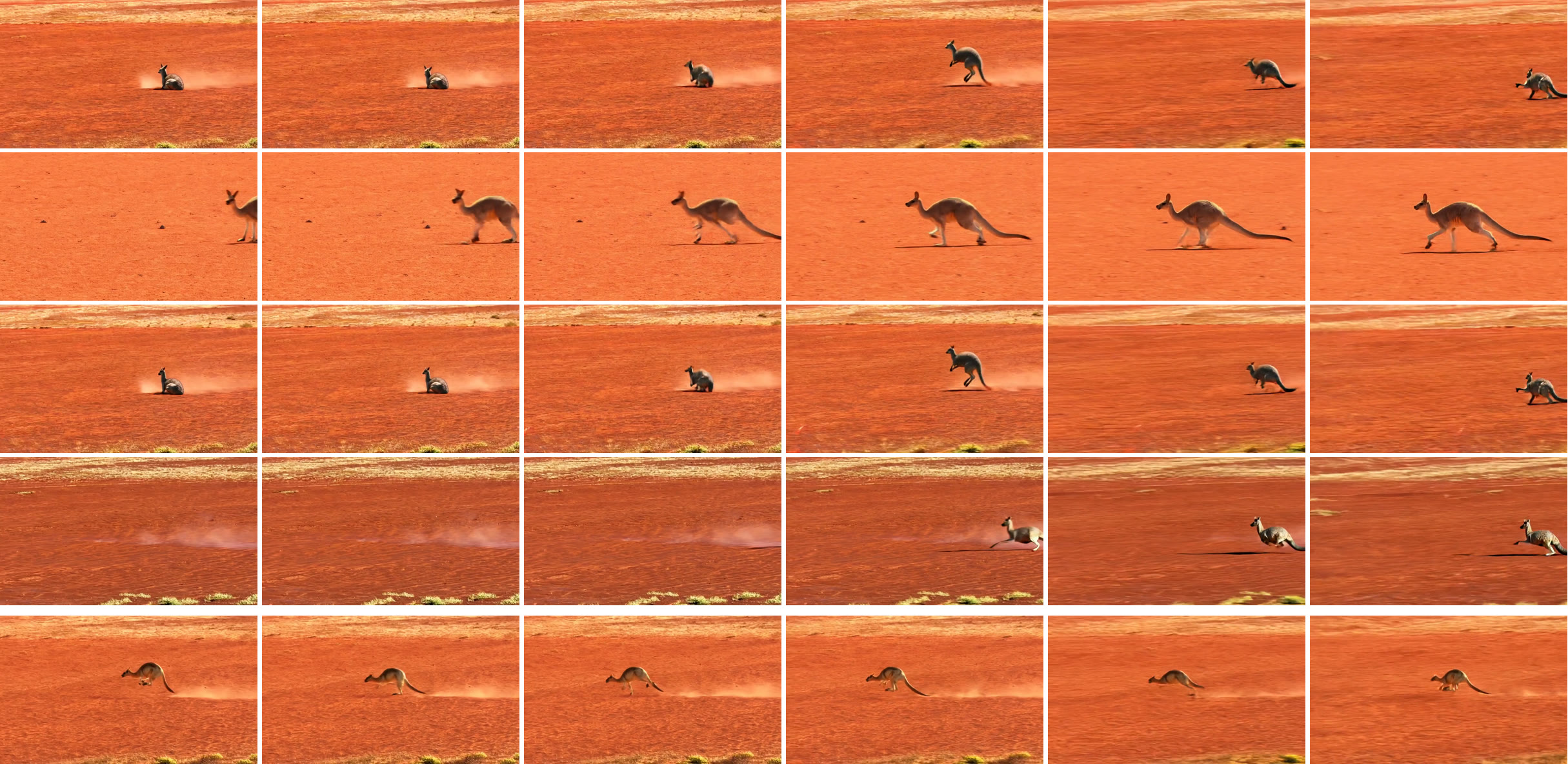}}{(b) Subject persistence}{\fiverulelabels}{5}{
    \gbox[hlbad]{0}{1}{0.55}{0.32}{0.80}{0.68}
    \gbox[hlbad]{1}{0}{0.80}{0.15}{0.995}{0.70}
    \gbox[hlbad]{3}{1}{0.50}{0.35}{0.99}{0.72}
    \gbox{4}{0}{0.40}{0.20}{0.76}{0.62}
    \gbox{4}{1}{0.32}{0.20}{0.70}{0.62}}
  \caption{Wan~2.1. \textbf{(a)}~\emph{``A deer with large antlers leaps over a fallen log
  in a sunlit forest''} (seed 314159). Baselines omit the antlers or lose them across frames;
  \trcg{} \textbf{\textit{keeps the same antlered buck}}. \textbf{(b)}~\emph{``A kangaroo hops
  across a dry red plain in the Australian outback, side tracking shot''} (seed
  314159). Baselines crop the kangaroo, show it late or omit it; \trcg{}
  \textbf{\textit{shows one kangaroo hopping in every displayed frame}}.}
  \label{fig:app-deer}
\end{figure}

\begin{figure}[!tbp]
  \centering
  \appexample{\includegraphics[width=0.86\textwidth]{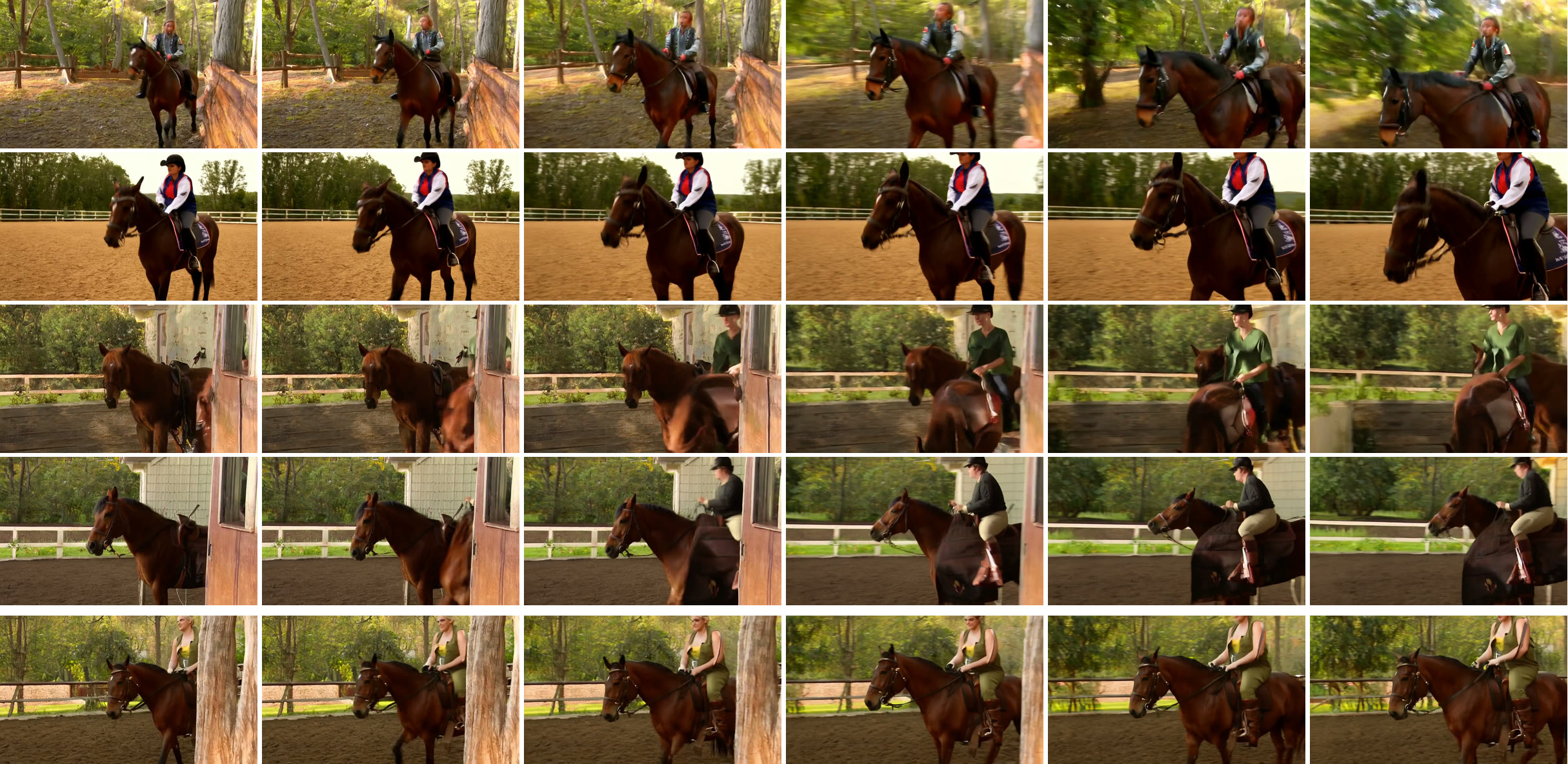}}{(a) Horse}{\fiverulelabels}{5}{
    \gbox[hlbad]{2}{0}{0.35}{0.15}{0.83}{0.96}
    \gbox[hlbad]{3}{0}{0.30}{0.15}{0.83}{0.96}
    \gbox{4}{0}{0.35}{0.02}{0.83}{0.96}}\\[10pt]
  \appexample{\includegraphics[width=0.86\textwidth]{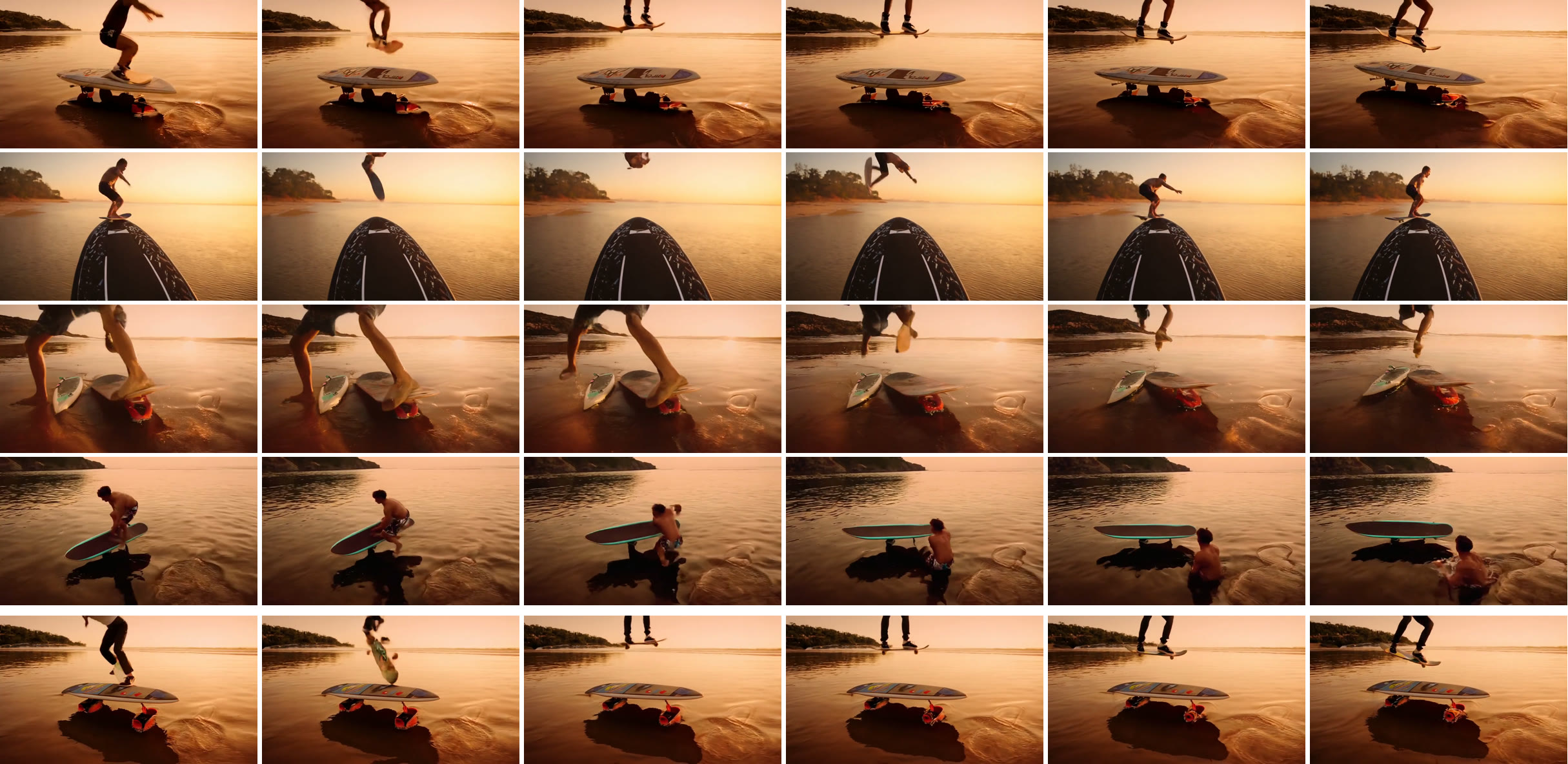}}{(b) Skateboard and surfboard}{\fiverulelabels}{5}{
    \gbox[hlbad]{2}{1}{0.12}{0.41}{0.71}{0.97}
    \gbox[hlbad]{3}{3}{0.16}{0.30}{0.81}{0.74}
    \gbox{4}{1}{0.36}{0.10}{0.58}{0.47}
    \gbox{4}{1}{0.20}{0.40}{0.76}{0.83}}
  \caption{Wan~2.1. \textbf{(a)}~\emph{``A person rides a brown horse past a wooden post''} (seed 104729): TCFG and CFG-Zero$^\star$ start with a riderless horse;
  \trcg{} \textbf{\textit{keeps one rider on one horse from the first frame}}.
  \textbf{(b)}~\emph{``A skateboard flips midair, showing its wheels, while a surfboard floats flat below. Fixed side view''}
  (seed 1000033): TCFG distorts the boards, and CFG-Zero$^\star$ does not show a
  separate airborne skateboard. \trcg{} \textbf{\textit{shows the airborne flip
  and keeps the lower board stable}}.}
  \label{fig:qual-confirm}
\end{figure}

\newcommand{\hunyuanpanel}[4]{%
  \resizebox{\textwidth}{!}{%
  \begin{tikzpicture}[font=\footnotesize]
    \node[anchor=south west,inner sep=0] (a) at (0,0)
      {#1};
    \node[anchor=south] at ([yshift=12pt]a.north) {#2};
    \setgrid{6}{5}{424}{240}
    \begin{scope}[x={(a.south east)},y={(a.north west)}]
      \fiverulelabels
      \foreach \sampletime [count=\samplecol from 0] in {#3} {
        \pgfmathsetmacro{\samplex}
          {(\samplecol*(\gridcw+\gridgap)+0.5*\gridcw)/(6*\gridcw+5*\gridgap)}
        \node[anchor=south] at (\samplex,1) {\sampletime\,s};}
      #4
    \end{scope}
  \end{tikzpicture}}}

\newcommand{\hunyuanstrollerscarves}{%
  \hunyuanpanel{\includegraphics[width=0.86\textwidth]{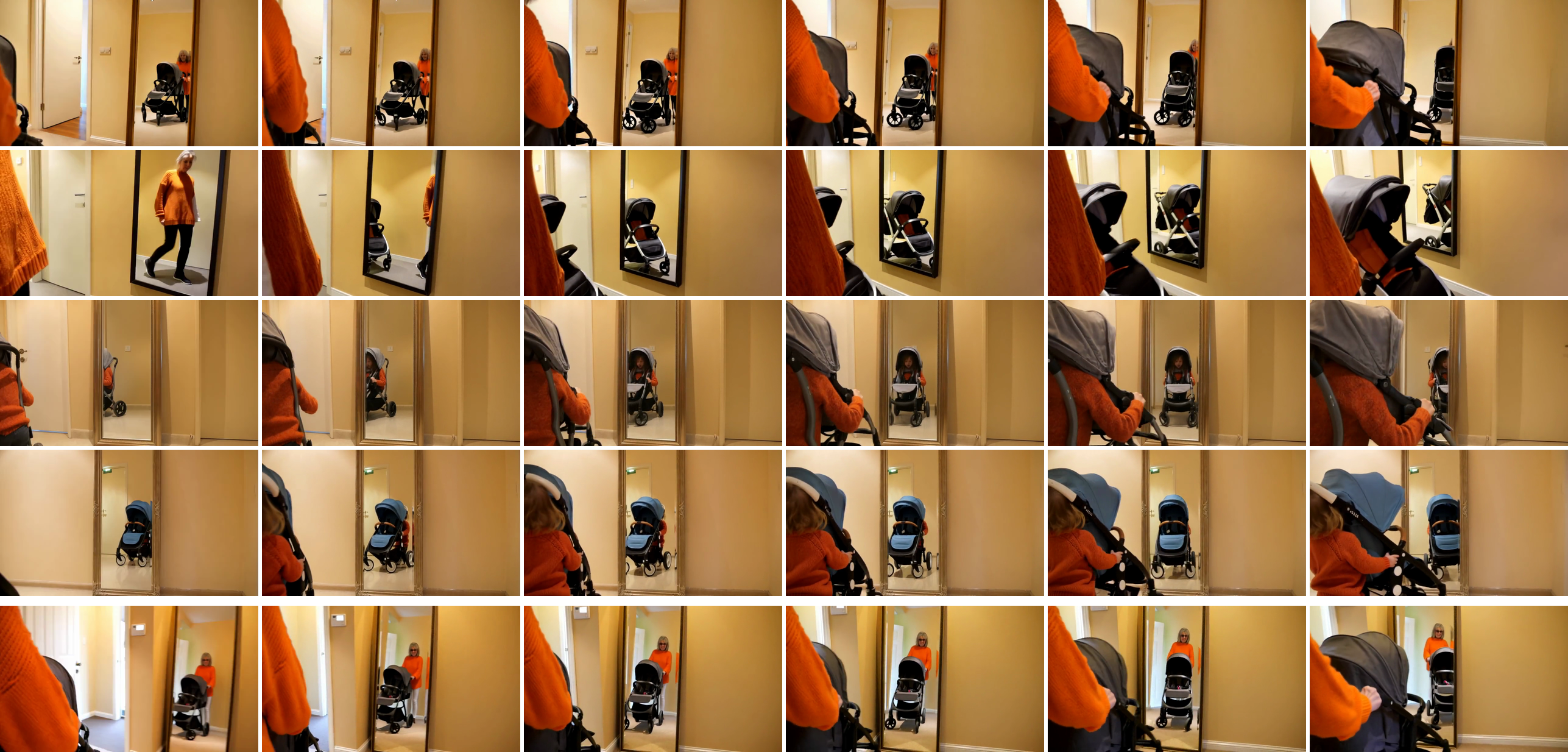}}{(a) Stroller and mirror}
    {0.00,1.00,1.79,2.17,2.50,2.96}{%
    \gbox[hlbad]{0}{4}{0.43}{0.20}{0.58}{0.60}
    \gbox[hlbad]{1}{3}{0.37}{0.10}{0.57}{0.71}
    \gbox[hlbad]{2}{4}{0.42}{0.15}{0.58}{0.72}
    \gbox[hlbad]{3}{4}{0.37}{0.15}{0.54}{0.71}
    \gbox{4}{3}{0.39}{0.13}{0.62}{0.89}
    \gbox{4}{4}{0.41}{0.10}{0.61}{0.88}
    \gbox{4}{5}{0.43}{0.10}{0.60}{0.86}}\\[10pt]
  \hunyuanpanel{\includegraphics[width=0.86\textwidth]{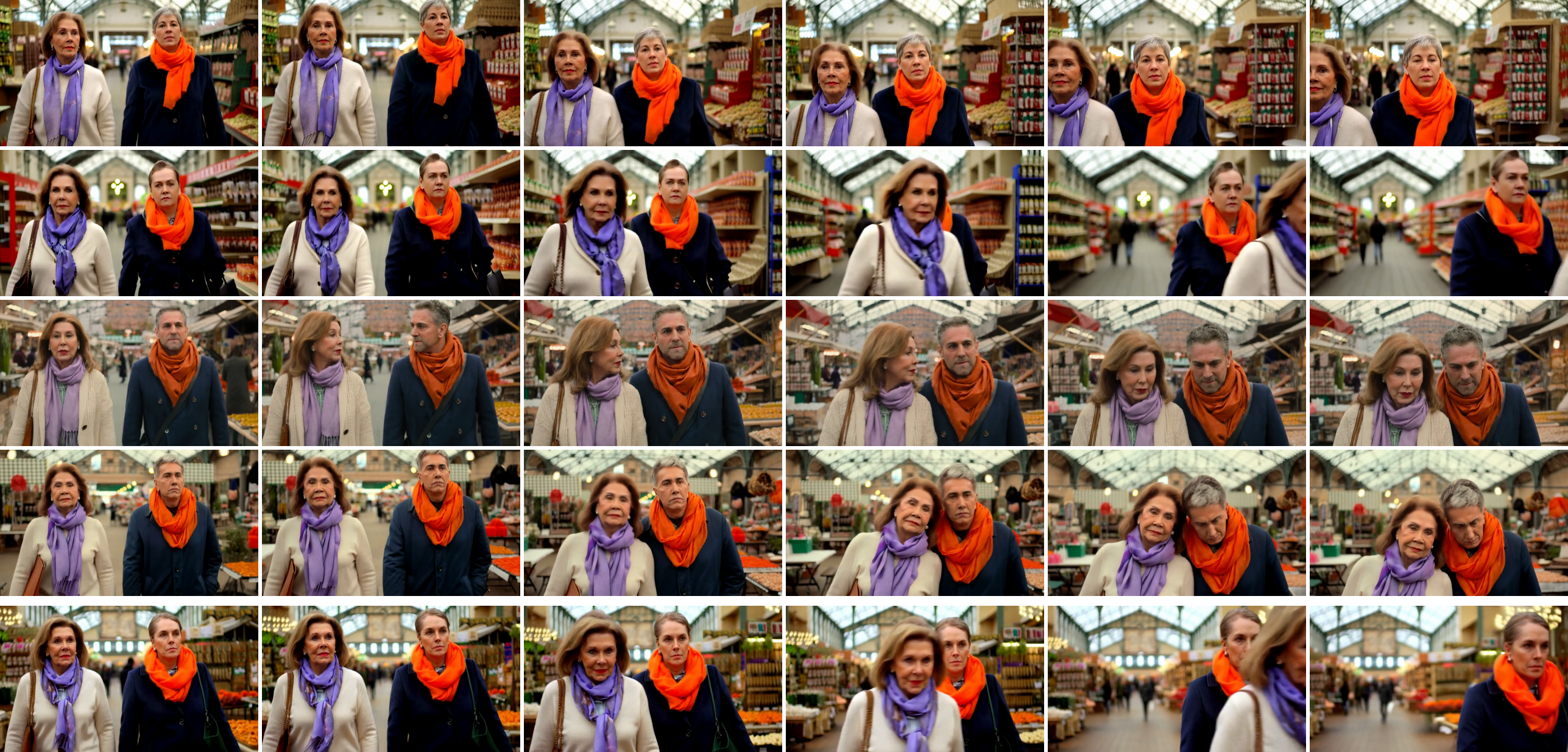}}{(b) Crossing in a covered market}
    {0.00,1.50,3.00,3.50,4.38,4.75}{%
    \gbox[hlbad]{2}{2}{0.51}{0.01}{0.67}{0.43}
    \gbox[hlbad]{2}{5}{0.49}{0.15}{0.69}{0.66}
    \gbox[hlbad]{3}{2}{0.52}{0.00}{0.68}{0.41}
    \gbox[hlbad]{3}{5}{0.48}{0.18}{0.70}{0.69}
    \gbox{4}{2}{0.52}{0.04}{0.68}{0.45}
    \gbox{4}{5}{0.74}{0.03}{0.95}{0.43}}}

\newcommand{\hunyuanbadgerastronaut}{%
  \hunyuanpanel{\includegraphics[width=0.86\textwidth]{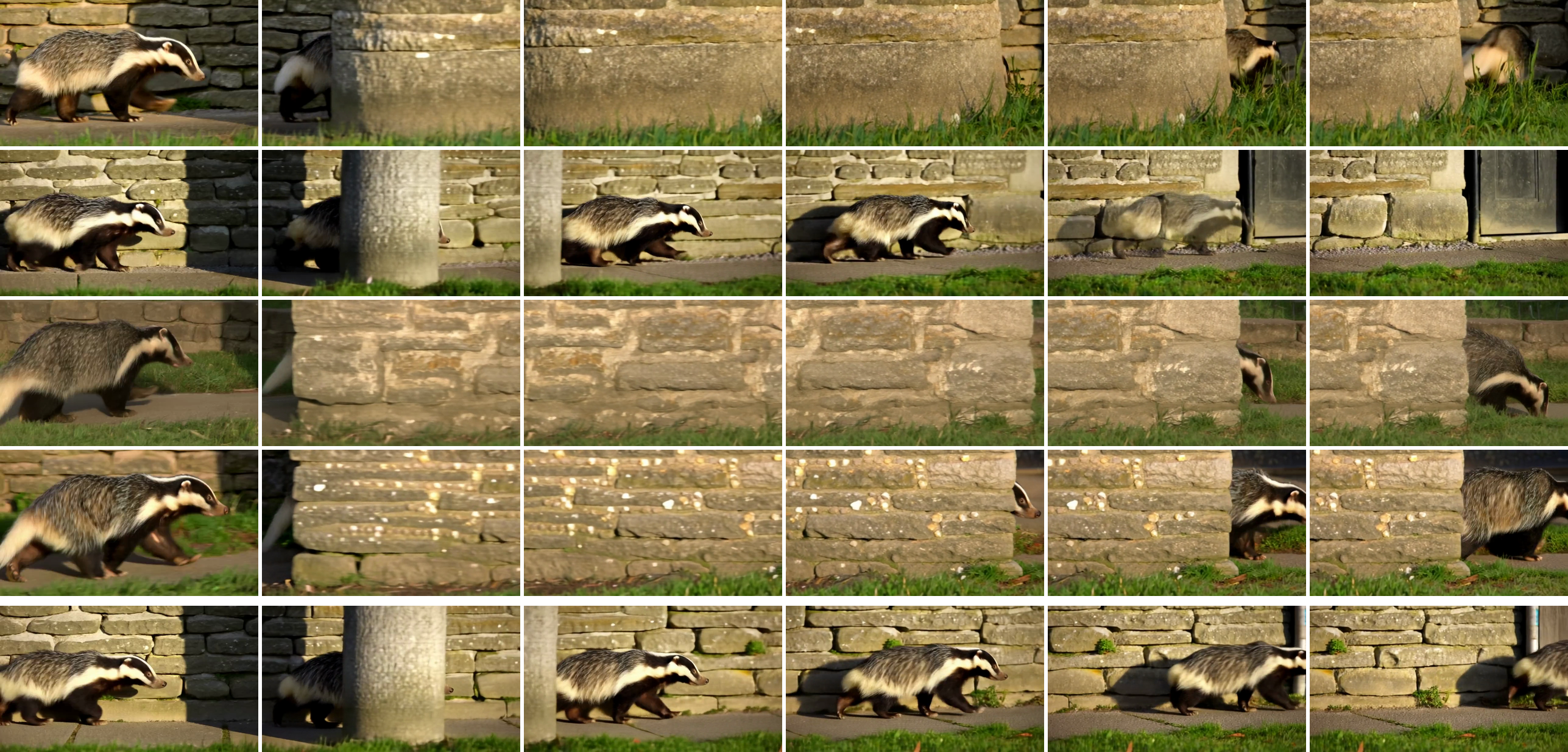}}{(a) Badger behind a stone pillar}
    {0.00,1.79,2.71,3.79,4.42,5.00}{%
    \gbox[hlbad]{0}{4}{0.69}{0.22}{0.94}{0.72}
    \gbox[hlbad]{1}{4}{0.16}{0.29}{0.78}{0.82}
    \gbox[hlbad]{1}{5}{0.52}{0.29}{0.98}{0.82}
    \gbox[hlbad]{2}{4}{0.69}{0.28}{0.90}{0.77}
    \gbox[hlbad]{3}{4}{0.69}{0.20}{0.99}{0.79}
    \gbox{4}{1}{0.29}{0.03}{0.75}{0.96}
    \gbox{4}{2}{0.11}{0.29}{0.73}{0.86}
    \gbox{4}{3}{0.13}{0.26}{0.86}{0.87}
    \gbox{4}{4}{0.35}{0.24}{0.99}{0.83}}\\[10pt]
  \hunyuanpanel{\includegraphics[width=0.86\textwidth]{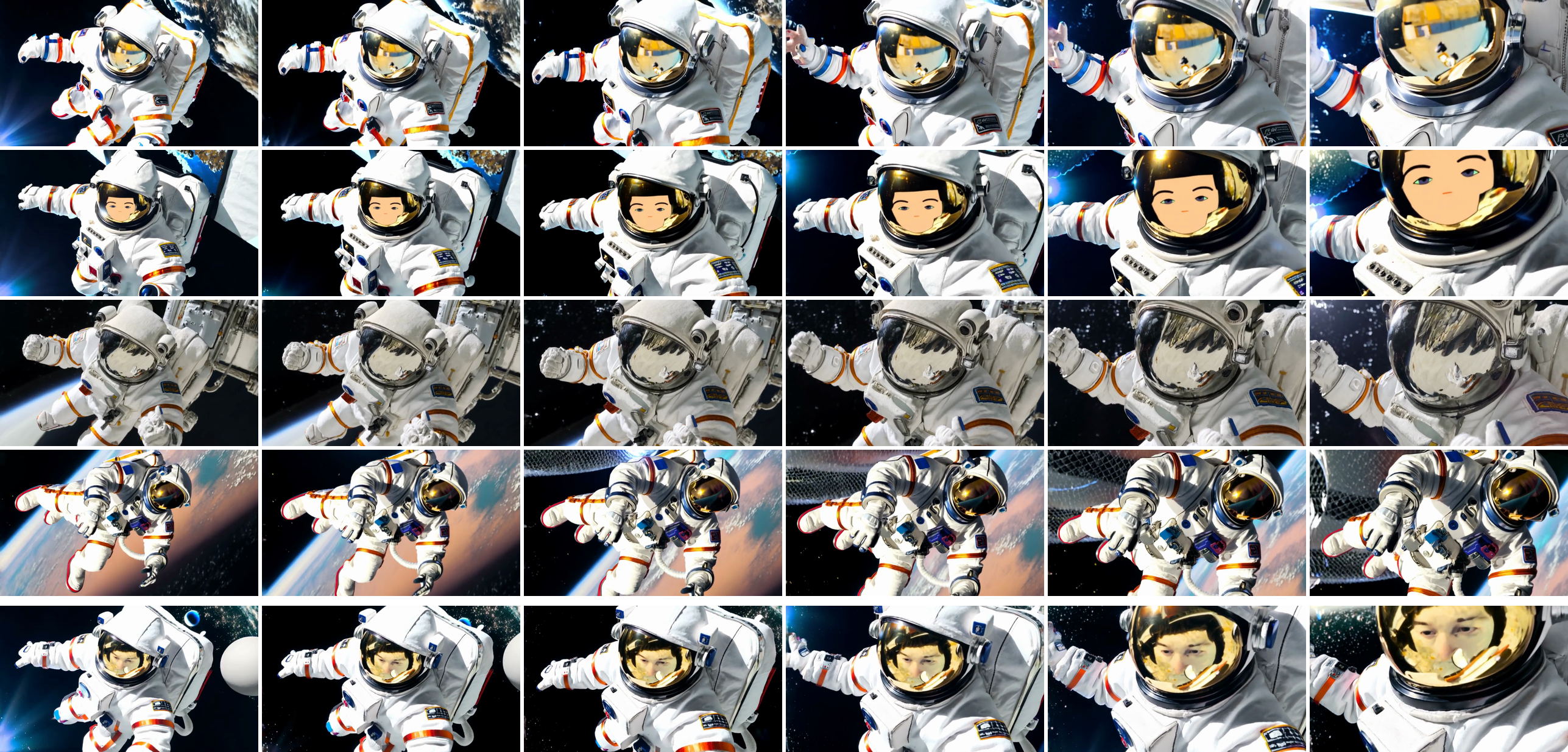}}{(b) Zoom toward an astronaut}
    {0.00,1.00,2.00,2.75,3.75,4.75}{%
    \gbox[hlbad]{0}{4}{0.22}{0.12}{0.64}{0.64}
    \gbox[hlbad]{0}{5}{0.22}{0.02}{0.74}{0.61}
    \gbox[hlbad]{1}{4}{0.29}{0.12}{0.62}{0.64}
    \gbox[hlbad]{1}{5}{0.35}{0.01}{0.76}{0.55}
    \gbox[hlbad]{2}{4}{0.25}{0.10}{0.68}{0.65}
    \gbox[hlbad]{2}{5}{0.27}{0.02}{0.71}{0.64}
    \gbox[hlbad]{3}{4}{0.65}{0.14}{0.89}{0.54}
    \gbox[hlbad]{3}{5}{0.66}{0.16}{0.94}{0.60}
    \gbox{4}{4}{0.31}{0.18}{0.61}{0.59}
    \gbox{4}{5}{0.34}{0.01}{0.73}{0.52}}}

\begin{figure}[!tbp]
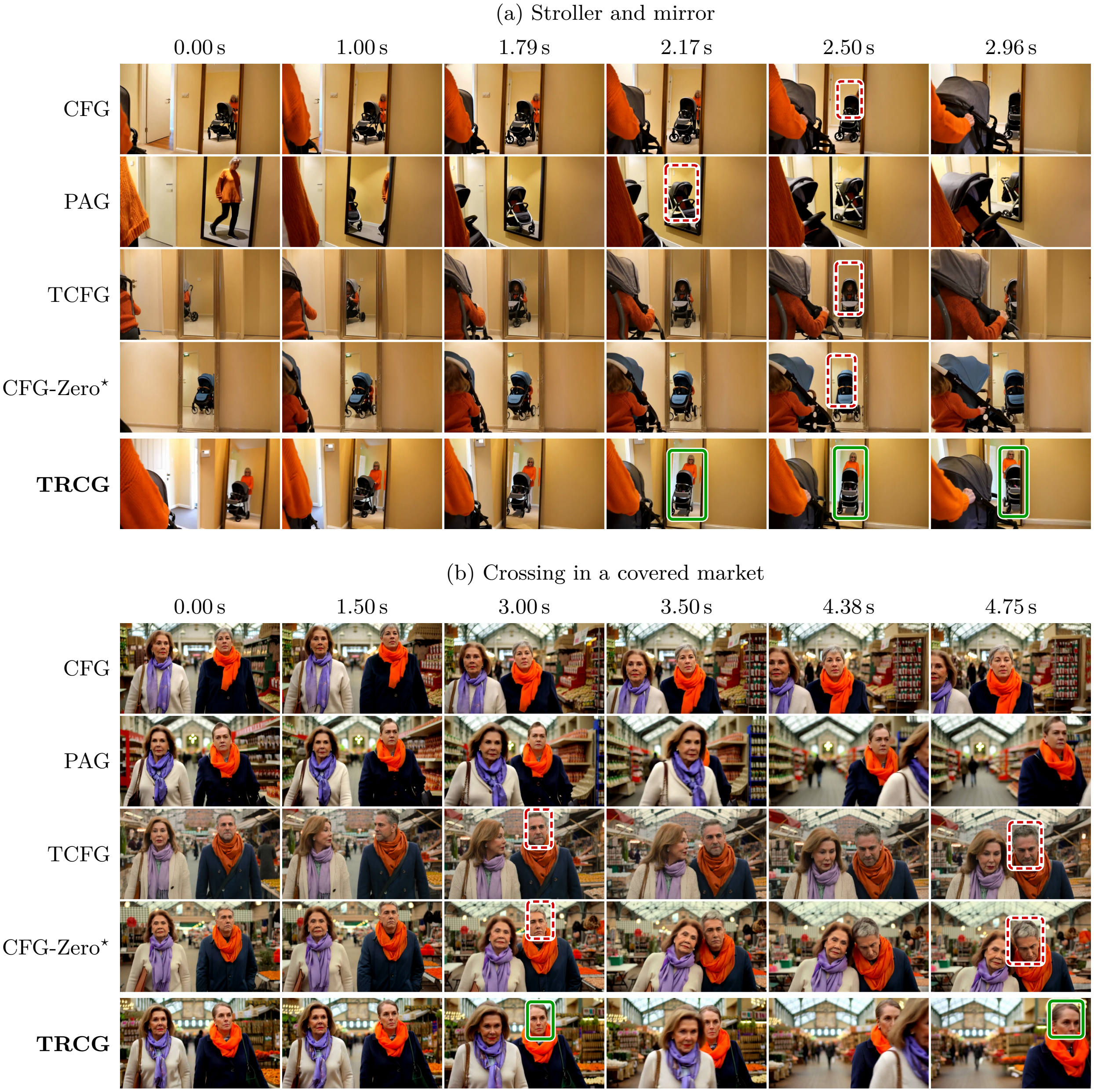

  \centering
  \hunyuanstrollerscarves
  \caption{\BackboneB{}. \textbf{(a)}~\emph{``A person in an orange sweater
  wheels a stroller past a tall narrow hallway mirror. Static view shows the
  real stroller and its moving reflection together where they overlap.''} (seed
  2870644). The reflected adult is partly or fully missing in the boxed baseline frames.
  \trcg{} \textbf{\textit{keeps the reflected adult and stroller together}} as
  the real stroller enters the frame.
  \textbf{(b)}~\emph{``Two adults cross in a covered market aisle, one in a
  cream cardigan with a purple scarf, the other in a navy coat with an orange
  scarf. Fixed wide view separates their silhouettes before and after they
  overlap.''} (seed 1823354). PAG also depicts the crossing. In the boxed TCFG and CFG-Zero$^\star$
  frames, the adult in the orange scarf has facial features distinct from
  those in the corresponding \trcg{} frames. \trcg{}
  \textbf{\textit{keeps the adult's face recognizable before and after the
  overlap}}.}
  \label{fig:app-hunyuan-stroller-scarves}
\end{figure}

Figures~\ref{fig:app-hunyuan-stroller-scarves}
and~\ref{fig:app-hunyuan-badger-astronaut} show four examples on
HunyuanVideo~1.5, with matched times in seconds within each panel.

\begin{figure}[!tbp]
  \centering
  \hunyuanbadgerastronaut
  \caption{\BackboneB{}. \textbf{(a)}~\emph{``A badger trots beside a low stone
  wall at dawn, disappears behind a wide stone pillar, and comes back into view
  on the right. Fixed wide shot.''} (seed 683119). In PAG, the badger turns
  translucent at 4.42\,s and disappears by 5.00\,s. \trcg{}
  \textbf{\textit{shows the badger continuing along the wall after it
  reappears}}.
  \textbf{(b)}~\emph{``An astronaut flying in space, zoom in''} (seed 1000033).
  CFG and TCFG primarily show reflections in the visor. PAG renders a stylized
  face, and CFG-Zero$^\star$ retains a wider shot. As the camera moves closer,
  \trcg{} \textbf{\textit{preserves a recognizable human face through the visor}}.}
  \label{fig:app-hunyuan-badger-astronaut}
\end{figure}

\end{document}